\documentclass[11pt]{article}
\usepackage{arxiv}
\usepackage{amsmath,amssymb,mathtools,amsthm}
\usepackage{booktabs,graphicx,multirow,subcaption}
\usepackage{placeins}
\usepackage{algorithm,algorithmic}
\usepackage[numbers,sort&compress]{natbib}

\renewcommand{\cite}[1]{\citep{#1}}
\newcommand{\BibStyle}{unsrtnat}

\shorttitle{FlashRUA: Slow-Early, Fast-Late Robot-Use Agents}
\title{FlashRUA: Slow-Early, Fast-Late Robot-Use Agents via Amortized Action Queues, Quick Preemption, and Queue-Level RL}
\author{
  \textbf{Lin Yao}\\[3pt]
  School of Computer Science, Shanghai Jiao Tong University, Shanghai, China\\
  Zhongguancun Academy, Beijing, China\\[2pt]
  \texttt{lin.yao@sjtu.edu.cn}
}

\begin{document}

\maketitle

\begin{abstract}
Robot-Use Agents (RUAs) let vision-language models control robots via perception-and-motion harnesses, yet coupling motion with visual termination forces either slow step-wise replanning or brittle open-loop scripts.
We introduce \textbf{FlashRUA}, a \emph{slow-early, fast-late} protocol over unmodified 7D \texttt{OSC\_POSE} control pairing a deployment-time non-privileged harness with optional local 7B queue learning.
Offloading termination to a two-tier monitor---same-cycle proprioceptive \texttt{NEXT}/\texttt{ABORT} control plus a lightweight visual Spotter (\texttt{PASS}/\texttt{ABORT})---strips perception out of skills into blindfolded micro-actions, unlocking AST Parameter Lifting, amortized multi-stage Action Queues, and modular perception/VLA plugins.
Across 560 audited LIBERO-PRO episodes (80 tasks, strict 220--520 steps), FlashRUA reaches 57.5\% without external vision weights (RGB-D only), 65.0\% single-attempt with shared SAM3 ($+27.5$\,pp over same-machine Fast-RUA, $p=0.00020$, 3.6--3.8 calls/win), and 80.0\% across up to 3 sim-paused attempts without VLA or notes; attaching frozen $\pi_{0.5}$ lifts Standard LIBERO to 70.0\% in 2.9 calls/win.
On pure-RGB simulated Tower of Hanoi, FlashRUA compresses wakeups $82 \to 5$ ($5.6\times$ lower simulator-scheduled time), and asymmetric teacher-to-RGB SFT plus on-policy PAP-GRPO lifts a local 7B planner from 0.0\% to 83.3\% across 84 unseen layouts ($+19.0$\,pp over SFT, $p=0.0070$).
\end{abstract}

\section{Introduction}
\label{sec:intro}

Generalist robot manipulation has centered on end-to-end Vision-Language-Action (VLA) models trained on large teleoperation datasets~\cite{kim2024openvla,black2024pi0,nvidia2025gr00t}.
While strong in-distribution, frozen VLAs degrade sharply under object swaps or rephrased goals: in our anchor check (Section~\ref{sec:res_pro}), official \texttt{pi05\_libero} scores 95.0\% on Standard LIBERO yet drops $-68.8$\,pp to 26.2\% on LIBERO-PRO.
Robot-Use Agents (RUAs) offer a complementary paradigm in which vision-language models control robots directly through perception-and-motion harnesses, retaining zero-shot reasoning and composing modularly with external vision or VLA plugins without retraining monolithic weights~\cite{capx2026,roboharness2026,captain2026,robouniverse2026}.

\paragraph{The Horizon--Latency Dilemma.}
Deploying RUAs in continuous physical control forces a fork between two regimes:
(1)~\emph{Fast RUAs} shrink or distill the planner so each call takes milliseconds, enabling frequent short-horizon replanning at the expense of multi-step 3D reasoning without task-specific post-training;
(2)~\emph{Amortized Slow-Planner RUAs (``Slow Early, Fast Late'')} keep a strong, deliberate Slow Planner and slash episode cost by minimizing \emph{how many times it wakes up}.
Naive open-loop scripting fails here because mid-execution drift causes unrecoverable overruns, while existing skill libraries~\cite{wang2023voyager,lrll2024,aspire2026,racap2026,acecap2026} bundle rigid perception checks inside skills and VLM monitors such as MotorMind~\cite{motormind2026} intervene only at blocking action boundaries.

\begin{figure}[t]
\centering
\begin{subfigure}[b]{0.535\linewidth}
    \centering
    \includegraphics[width=\linewidth]{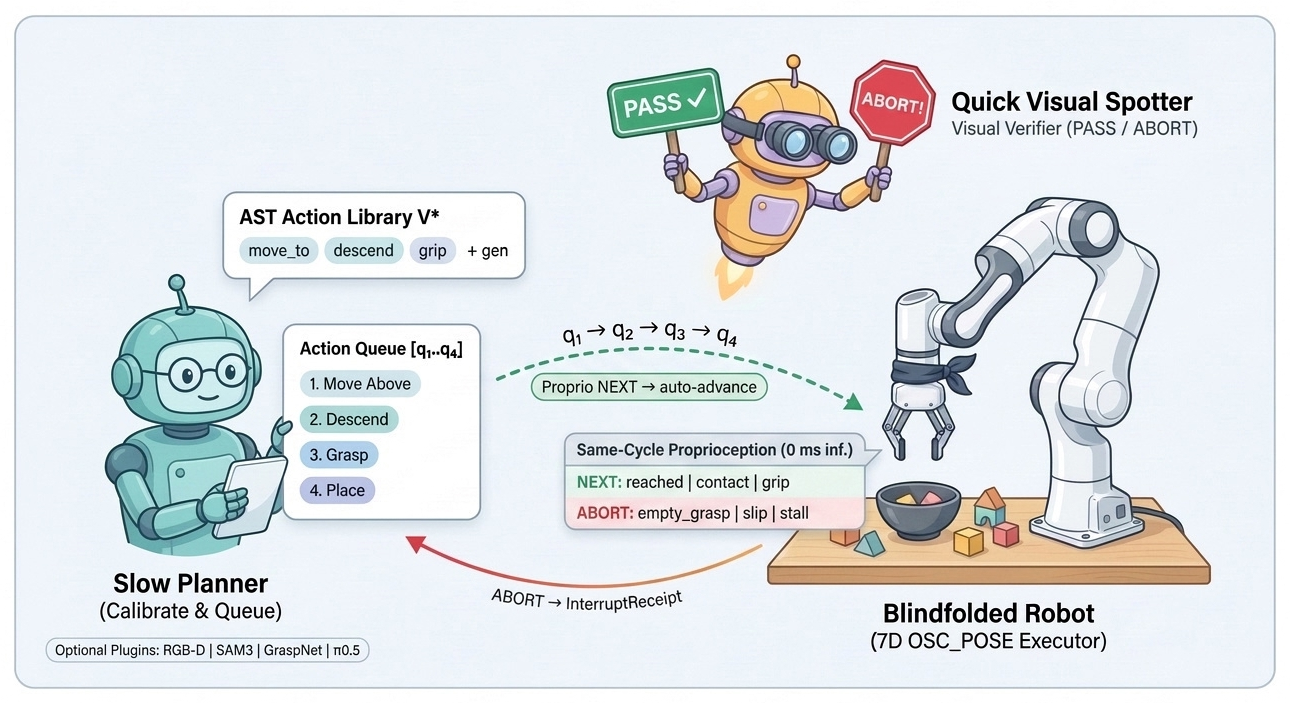}
    \caption{Intuition: Blindfolded Tabletop Queue \& Two-Tier Preemption}
    \label{fig:intuition}
\end{subfigure}
\hfill
\begin{subfigure}[b]{0.445\linewidth}
    \centering
    \includegraphics[width=\linewidth]{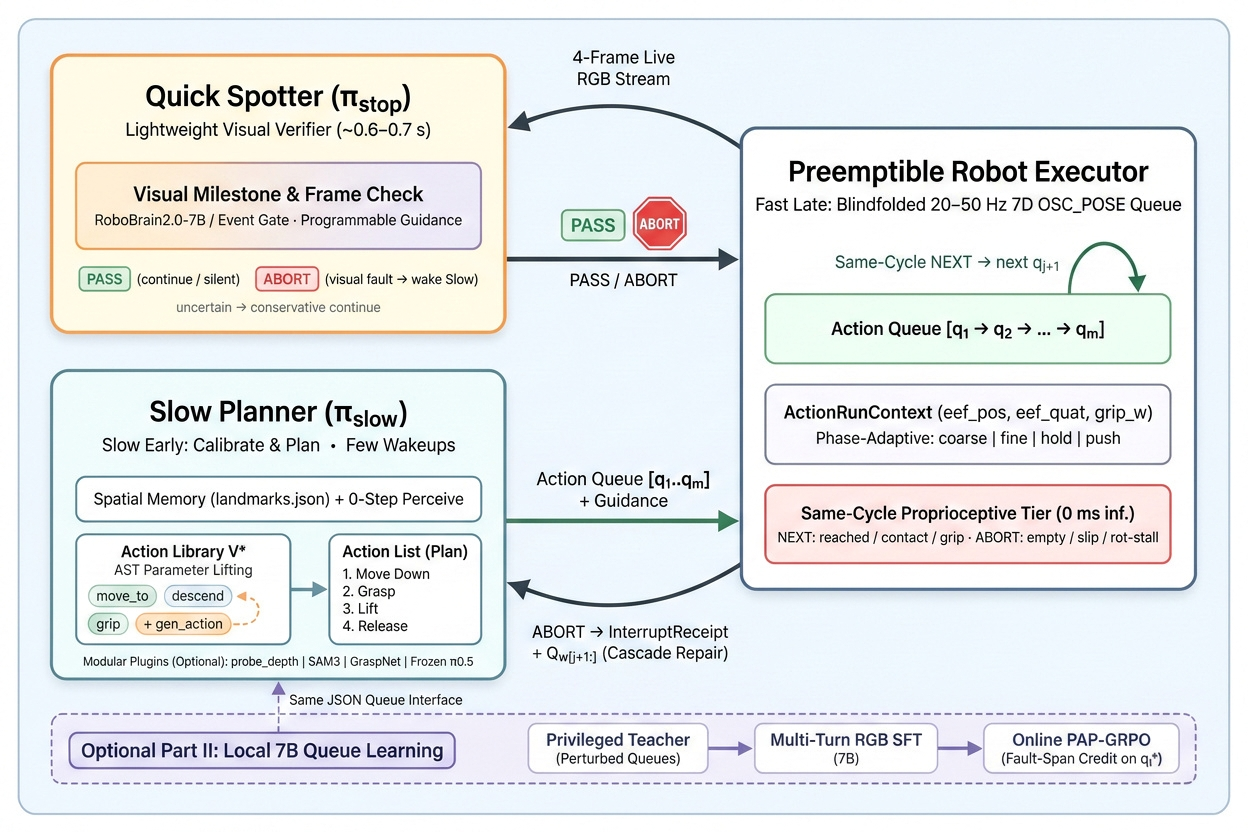}
    \caption{FlashRUA System Architecture (Part~I + Optional Part~II)}
    \label{fig:arch}
\end{subfigure}
\caption{\textbf{Overview of FlashRUA.} (a)~Blindfolded manipulation intuition: a deliberate Slow Planner composes a multi-stage \texttt{Action Queue} from an AST-lifted \texttt{Action Library}, same-cycle proprioception advances clean sub-steps (\texttt{NEXT}) and halts physical faults (\texttt{ABORT}), and a lightweight visual Spotter verifies encoder-invisible progress (\texttt{PASS}/\texttt{ABORT}). (b)~Unified executor architecture uniting Part~I (training-free 7D \texttt{OSC\_POSE} queue harness, two-tier preemption, and modular plugins) with optional Part~II (local 7B multi-turn SFT and online PAP-GRPO over the same JSON queue interface).}
\label{fig:framework}
\end{figure}

\paragraph{Key Idea: Action--Stop Factorization.}
We ask: \emph{can decoupling visual termination from low-level motion convert repeated code generation into amortized, step-preemptible Action Queues?}
Like a three-role blindfolded game (Figure~\ref{fig:framework}a), FlashRUA strips perception out of skills into 3--10 line \emph{blindfolded micro-actions} guarded by two-tier preemption: same-cycle encoder control (\texttt{NEXT} on pose/contact/grip convergence; \texttt{ABORT} on \texttt{empty\_grasp}, \texttt{proprio\_slip}, \texttt{proprio\_stall}) and a lightweight visual Spotter (\texttt{PASS}/\texttt{ABORT}).
This single decoupling unlocks a three-step chain:
(i)~uniform pure-motion loops enable automatic \emph{AST Parameter Lifting} into a compact Action Library $\mathcal{V}^*$;
(ii)~front-loaded calibration (\texttt{landmarks.json} or 0-step RGB-D/plugin queries) lets the Slow Planner dispatch multi-stage \emph{Action Queues} $[q_1,\dots,q_m]$ and sleep while \texttt{NEXT} auto-advances and \texttt{ABORT} triggers one-pass cascade repair; and
(iii)~the exact same JSON queue protocol supports optional local 7B post-training via asymmetric privileged-teacher-to-RGB SFT and on-policy queue-level RL (PAP-GRPO).

\paragraph{Contributions.}
We structure FlashRUA cleanly into \textbf{Part~I (Training-Free Harness, deployment-time non-privileged)} and \textbf{Part~II (Optional Local 7B Queue Learning, deployment-time non-privileged)}:
\begin{enumerate}
    \item \emph{Preemptible Blindfolded Action-Queue Protocol (Part~I, Sections~\ref{sec:method_factor}--\ref{sec:method_preempt}):} Decoupling motion from step-level termination (same-cycle proprioceptive \texttt{NEXT}/\texttt{ABORT} + lightweight visual Spotter) enables automatic AST Parameter Lifting, front-loaded calibration, and amortized multi-stage Action Queues over unmodified 7D \texttt{OSC\_POSE} control.
    \item \emph{Modular Perception \& VLA Plugin Contract (Part~I, Section~\ref{sec:modular_plugins}):} Calibrated RGB-D probing, shared SAM3, Contact-GraspNet, and frozen $\pi_{0.5}$ attach via minimal additive interface lines over the exact same guarded 7D \texttt{OSC\_POSE} queue executor.
    \item \emph{Queue-Level Distillation \& Intra-Queue Fault-Span RL (Part~II, Section~\ref{sec:posttrain_rl}):} Asymmetric teacher-to-RGB multi-turn recovery SFT plus on-policy PAP-GRPO (assigning localized negative credit to the offending queued action's token span) trains a local 7B planner over the identical JSON queue interface.
    \item \emph{Comprehensive Empirical Validation (Section~\ref{sec:results}):} We answer three core research questions across LIBERO-PRO (80 tasks, 560+ audited episodes), Standard LIBERO (40 tasks), pure-RGB simulated Tower of Hanoi / \texttt{libero\_10} / RoboSuite / \texttt{libero\_spatial}, and 84 unseen randomized layouts for 7B post-training.
\end{enumerate}

\section{Related Work}
\label{sec:related}

\paragraph{Robot-Use Agents and Skill Consolidation.}
Extending Code-as-Policies~\cite{liang2023cap}, recent RUA harnesses scale interactive code generation and primitive composition, including CaP-X~\cite{capx2026}, HexaAnything~\cite{hexaanything2026}, RoboHarness~\cite{roboharness2026}, CaPtain~\cite{captain2026}, RoboUniverse-10K~\cite{robouniverse2026}, RoboHarness-RL~\cite{roboharnessrl2026}, Fast-RUA~\cite{fastrua2026}, Phycoder~\cite{phycoder2026}, X-Harness~\cite{xharness2026}, CaAP~\cite{caap2026}, and ChunkAct~\cite{chunkact2026}; parallel library-learning works consolidate skills via episodic or macro abstraction~\cite{wang2023voyager,zhang2023boss,lrll2024,asd2024,aspire2026,hero2026,skillcomposer2026,harecap2026,racap2026,acecap2026,pcp2026}.
Unlike ChunkAct (offline fixed routines with embedded verification) or CaAP (program-invoked capture windows and cross-trial reuse), FlashRUA keeps every library entry strictly blindfolded, applies automatic AST Parameter Lifting over continuous 6-DoF velocity literals online, and externalizes continuous termination to a two-tier monitor.

\paragraph{Runtime Monitoring and Asynchronous Orchestration.}
Decoupling motion from termination connects the Options framework~\cite{bacon2017optioncritic} with dual-system VLAs~\cite{rtc2025,fastinslow2025,onetwovla2026,zetta2026,pica2026,vlacorrector2026,arc2026}, VLM monitors (Code-as-Monitor~\cite{cam2025}, FIPER~\cite{fiper2025}, StageGuard~\cite{stageguard2026}, AgentChord~\cite{agentchord2026}, React~\cite{react2026}, ProAct-VLM~\cite{proactvlm2026}, MotorMind~\cite{motormind2026}), and asynchronous agents: RA-RT~\cite{rart2026} schedules pre-built skills and frozen $\pi_{0.5}$ under a 1$\times$ real-time clock, while ReSOAR~\cite{resoar2026} runs event--condition--action graphs over high-level navigation APIs.
FlashRUA complements these by uniting step-level preemption (same-cycle encoder reflexes + lightweight visual Spotter) with AST-lifted blindfolded Action Queues over unmodified 7D \texttt{OSC\_POSE} control, and includes a clock-only stopping control following EgoOddball~\cite{egooddball2026}.

\paragraph{Latency-Aware Post-Training and Fine-Grained Credit Assignment.}
Embodied RL methods target efficiency and localized blame: ThinkAct~\cite{thinkact2025}, Fast-RUA~\cite{fastrua2026}, RoboHarness-RL~\cite{roboharnessrl2026}, and FlashRobo~\cite{flashrobo2026} penalize reasoning tokens or stalls, while InSync~\cite{insync2026}, Phycoder~\cite{phycoder2026}, CaPtain~\cite{captain2026}, and ESC~\cite{esc2026} refine turn- or milestone-level credit.
FlashRUA combines an analytical end-to-end time proxy under a hard legality gate with \emph{intra-queue action-span credit assignment} (PAP-GRPO), mapping runtime fault receipts directly onto the offending queued action's token span.

\section{Method}
\label{sec:method}

FlashRUA is organized as a \textbf{unified executor protocol}—unmodified 7D \texttt{OSC\_POSE} blindfolded Action Queues, two-tier preemption (same-cycle deterministic proprioceptive reflexes plus a lightweight visual Spotter), and structured \texttt{InterruptReceipt} cascade repair—deployed across two clean parts:
\textbf{Part~I (Training-Free Harness, Sections~\ref{sec:method_factor}--\ref{sec:modular_plugins})} runs one unified blindfolded 7D \texttt{OSC\_POSE} queue executor with two-tier preemption—either from a minimal pure-RGB cold start ($\mathcal{V}_0=\emptyset$, AST Parameter Lifting, \texttt{landmarks.json}; Section~\ref{sec:res_hanoi}, Appendices~\ref{app:cross}--\ref{app:spatial}) or with modular RGB-D/perception/VLA plugins attached over the exact same executor (Section~\ref{sec:res_pro}).
\textbf{Part~II (Optional Local 7B Post-Training, Section~\ref{sec:posttrain_rl})} keeps the exact same JSON queue executor over a fixed converged 6-primitive library $\mathcal{V}^*$ and trains a compact local 7B planner via asymmetric privileged-teacher-to-RGB SFT and on-policy PAP-GRPO (Section~\ref{sec:res_rl}).
Table~\ref{tab:eval_matrix} summarizes every shared invariant and per-instantiation difference.

\subsection{Two-Regime Latency Analysis and Action--Stop Factorization}
\label{sec:method_factor}
We consider tabletop manipulation controlled at frequency $f_{\text{ctrl}} = 20\text{--}50\,\text{Hz}$ over discrete control steps indexed by $t$, using clipped normalized end-effector pose deltas $u_t = (v_x, v_y, v_z, \omega_x, \omega_y, \omega_z, g) \in \mathbb{R}^7$, where $(v_x, v_y, v_z)$ are translational velocities, $(\omega_x, \omega_y, \omega_z)$ are rotational velocities, and $g \in \{-1, +1\}$ is the gripper command.
At each step, the system observes dual camera streams (third-person \texttt{agentview} and eye-in-hand \texttt{wrist}) together with robot encoder proprioception $q_t$ (end-effector position \texttt{eef\_pos}, orientation \texttt{eef\_quat}, and finger width \texttt{gripper\_width}), while strictly excluding ground-truth 3D object poses, ground-truth segmentation masks, live task-grader feedback, cross-episode memory, and task-specific scripts.
In our minimal pure-RGB regime (used for cold-start mechanism dissection and 7B RL), depth maps, segmentation, grasp networks, and VLAs are disabled entirely, and we render only lightweight non-privileged coordinate cues directly onto the RGB inputs (base-frame axis border labels \texttt{-x/+x/-y/+y} on \texttt{agentview} and a hollow center alignment reticle on \texttt{wrist}).
When scaling to community RGB-D benchmarks (LIBERO-PRO and Standard LIBERO), optional calibrated RGB-D grounding and modular grasp or frozen VLA plugins attach over the exact same 7D \texttt{OSC\_POSE} queue executor (Section~\ref{sec:modular_plugins}).

Consider an episode requiring $S$ total control steps, executed across $N_{\text{wake}}$ Slow Planner wakeups that collectively dispatch $N_{\text{act}}$ micro-actions with per-action horizons $H_k$ ($\sum_{k=1}^{N_{\text{act}}} H_k = S$).
At wakeup $w \in \{1, \dots, N_{\text{wake}}\}$, the Slow Planner processes a prompt of $P_w$ tokens (encoding the task instruction $\ell$, current Action Library $\mathcal{V}_w$, persistent spatial memory $\mathcal{M}_w$, receipt history $\mathcal{H}_w$, and stop-boundary observations $o_w$) and generates $D_w$ serial output tokens:
\begin{equation}
    T_{\text{ep}} = \sum_{w=1}^{N_{\text{wake}}} \Big( T_{\text{prefill}}(P_w) + T_{\text{decode}}(D_w) \Big) + \sum_{k=1}^{N_{\text{act}}} T_{\text{exec},k}.
    \label{eq:latency}
\end{equation}
Equation~\eqref{eq:latency} reveals two distinct regimes for making Robot-Use Agents fast:
(i)~\emph{Fast RUAs} minimize per-call inference time $T_{\text{prefill}} + T_{\text{decode}}$ while keeping $N_{\text{wake}} \approx S / h$ large;
(ii)~\emph{Amortized Slow-Planner RUAs (``Slow Early, Fast Late'')} retain a strong, high-reasoning Slow Planner and instead drive $N_{\text{wake}} \ll N_{\text{act}} \ll S$ by investing early wakeups in spatial calibration and reusable primitives, then executing long multi-stage Action Queues without waking the Slow Planner.

\paragraph{Action--Queue and Two-Tier Preemption Factorization.}
FlashRUA realizes this \emph{slow-early, fast-late} regime by factorizing control into a deliberate Slow Planner $\pi_{\text{slow}}$ and a lightweight visual Spotter $\pi_{\text{stop}}$ paired with same-cycle proprioceptive control, coupled through an evolving Action Library $\mathcal{V}_w$ and spatial memory $\mathcal{M}_w$:
\begin{align}
    (Q_w, \Delta\mathcal{M}_w, \mathcal{G}_w) &\sim \pi_{\text{slow}}(\mathcal{V}_w, \mathcal{M}_w, \ell, \mathcal{H}_w, o_w), \label{eq:slow_policy} \\
    y_t &\sim \pi_{\text{stop}}(c_t, \mathcal{G}_w) \in \{\texttt{PASS}, \texttt{ABORT}\}, \label{eq:stop_policy}
\end{align}
where $Q_w = [q_1, \dots, q_m]$ is a multi-stage Action Queue (reducing to $m=1$ in single-action ablations), $\Delta\mathcal{M}_w$ updates persistent workspace landmarks (\texttt{landmarks.json}), and $\mathcal{G}_w$ optionally supplies natural-language \texttt{spotter\_guidance}.
Each queued item $q_j = (a_j, \theta_j, \phi_j, b_j, \gamma_j)$ specifies a primitive $a_j \in \mathcal{V}_w$ (or new \texttt{gen\_action}), continuous arguments $\theta_j$, a phase tag $\phi_j \in \{\texttt{coarse}, \texttt{fine}, \texttt{hold}, \texttt{push}\}$, an \texttt{intent\_brief} $b_j$, and an optional keyframe gate $\gamma_j \in \{\emptyset, \texttt{spotter}, \texttt{slow}\}$.
This factorization reduces every dominant term in Eq.~\eqref{eq:latency}:
\begin{itemize}
    \item \emph{Wakeup Compression ($N_{\text{wake}} \ll N_{\text{act}}$):} Clean sub-stage completions (\texttt{NEXT} or converged \texttt{hold}) advance directly from $q_j$ to $q_{j+1}$ inside the executor without waking $\pi_{\text{slow}}$; $\pi_{\text{slow}}$ wakes only when the queue finishes, a \texttt{slow} checkpoint is requested, or an \texttt{ABORT} fires.
    \item \emph{Decode Compression ($D_w \downarrow$):} Exposing the AST-lifted Action Library $\mathcal{V}_w$ in a KV-cached prefix replaces repeated code generation with compact \texttt{select} calls; batch \texttt{register\_tools} lets $\pi_{\text{slow}}$ initialize multiple primitives in a single early wakeup.
    \item \emph{Two-Tier Preemption:} Same-cycle deterministic encoder control (zero learned-model inference calls, evaluated within the 50\,ms / 20\,Hz control cycle) handles intra-action \texttt{NEXT} advancement and immediate physical \texttt{ABORT}, while a sub-second lightweight VLM Spotter targets encoder-invisible visual anomalies (\texttt{PASS}/\texttt{ABORT}), keeping $\pi_{\text{slow}}$ idle throughout motion.
\end{itemize}

\subsection{Blindfolded Function-Call Library and Amortized Action Queues}
\label{sec:method_lib}
At cold start ($w = 0$), the Action Library is empty ($\mathcal{V}_0 = \emptyset$) and the preemptible executor exposes strictly non-privileged actuation and encoder queries: \texttt{step\_ee\_vel}, \texttt{set\_gripper}, \texttt{should\_stop}, \texttt{eef\_pos()}, \texttt{eef\_quat()}, and \texttt{gripper\_width()}.
Zero vision or privileged object state is accessible inside any micro-action.

\paragraph{Innovation 1: AST Parameter Lifting into a Function-Call Library.}
A core obstacle in cold-start code generation is \emph{literal fragmentation}: even when $\pi_{\text{slow}}$ writes the same 2-line velocity loop across turns, hardcoding task-specific floats causes exact-AST hashing to stall at 0\% reuse.
Every newly generated micro-action (\texttt{gen\_action} or batch \texttt{register\_tools}) passes a strict AST sandbox ($\le 12$ non-comment lines, scalar \texttt{\{float, int\}} arguments, no imports/vision/nested loops, bounded exit guarded by \texttt{should\_stop()}).
After clean execution, a deterministic lifting operator $\mathcal{L}: c \mapsto (\tilde{c}, \Theta, \text{key})$ replaces hardcoded translational velocity literals in \texttt{step\_ee\_vel} with formal parameters $\Theta = (\texttt{vx}, \texttt{vy}, \texttt{vz})$ keyed by gripper mode (and canonicalizes zero-velocity holds to \texttt{close/open\_gripper\_hold()}):
\begin{equation}
\begin{aligned}
    \underbrace{\texttt{step\_ee\_vel(0.0, 0.35, -0.40, ..., -1)}}_{\text{hardcoded per-turn code (\texttt{gen})}}
    &\;\xrightarrow{\;\mathcal{L}\;}\;
    \underbrace{\texttt{def move\_ee\_open(vx, vy, vz): ...}}_{\text{reusable Function Call (\texttt{select})}}, \\
    \text{key} &= \mathrm{SHA256}\!\left(\mathrm{AST}(\tilde{c}),\, \mathrm{sorted}(\Theta)\right).
\end{aligned}
\label{eq:ast_lift}
\end{equation}
Thus repeated Python code synthesis collapses into low-token Function-Call \texttt{select} over a bounded library $\mathcal{V}^*$ (promotion, LRU pruning, and error-rate demotion rules in Appendix~\ref{app:impl}); in multi-stage queue tasks, $\pi_{\text{slow}}$ can also batch-register $\le 12$-line encoder-feedback primitives (e.g., proportional \texttt{move\_to}).

\paragraph{Innovation 2: Front-Loaded Calibration, Action Queues, and One-Pass Cascade Repair.}
To execute long queues without privileged object poses, $\pi_{\text{slow}}$ receives the current stop-boundary observation plus the last three stop-boundary keyframes (dual-view RGB paired with exact encoder poses), enabling it during opening wakeups to self-calibrate workspace geometry into persistent spatial memory \texttt{landmarks.json} ($\mathcal{M}_w$: table/clearance heights $z_{\text{table}}, z_{\text{clear}}$, container/peg centers, grasp-to-center offsets $\delta_{\text{grasp}} = p_{\text{eef}}^{\text{grasp}} - p_{\text{obj}}$, and self-recorded release coordinates).
Once calibrated, $\pi_{\text{slow}}$ dispatches a multi-stage JSON \emph{Action Queue} in a single wakeup and sleeps—for example:
\begin{quote}
\small\ttfamily
$Q_w = [\,q_1\!:\!\text{move\_to}(p_{\text{above}}),\; q_2\!:\!\text{descend\_until\_contact}(),\; q_3\!:\!\text{close\_gripper\_hold}(),\; q_4\!:\!\text{move\_to}(p_{\text{goal}})\,]$,
\end{quote}
where clean completions (\texttt{NEXT}) advance $q_1 \!\to\! q_2 \!\to\! q_3 \!\to\! q_4$ inside the executor with zero planner wakeups.
If an \texttt{ABORT} (from a proprioceptive reflex or visual Spotter) halts execution at item $q_j$ (e.g., \texttt{empty\_grasp} at $q_3$), the executor returns a structured \texttt{InterruptReceipt} $r_j = (o_{\text{stop}}, q_{\text{stop}}, H_j, \text{reason}_j)$ alongside the unexecuted suffix $Q_w[j+1:]$, letting $\pi_{\text{slow}}$ mark stale landmarks, update $\mathcal{M}_w$, and cascade-patch all remaining targets in a single recovery wakeup.

\subsection{Innovation 3: Two-Tier Quick Preemption (Proprioceptive Control + Visual Spotter)}
\label{sec:method_preempt}
While the executor runs item $q_j$ inside an isolated run context (owning its action ID, step counter, and preemption flag so stale verdicts from action $k$ can never halt action $k+1$), FlashRUA splits queue monitoring into two complementary tiers by sensor latency and observability:

\paragraph{Tier 1: Same-Cycle Proprioceptive \texttt{NEXT} Advancement and Contact \texttt{ABORT} Reflexes.}
Requiring zero learned-model inference calls (evaluated deterministically within each 50\,ms / 20\,Hz control cycle; exact thresholds in Appendix~\ref{app:impl}; physical robot actuation/braking latency remains unmeasured), the executor guards every control step.
Rather than relying on slow VLM polling for sub-action completion, intra-action \texttt{NEXT} lives directly inside the deterministic encoder loop: closed-loop primitives signal early completion via \texttt{mark\_reached()} upon pose convergence, \texttt{descend\_until\_contact} halts on contact, and \texttt{set\_gripper()} exits early once finger width stabilizes, advancing directly to $q_{j+1}$ with zero planner wakeups.
For immediate physical \texttt{ABORT}, three deterministic reflexes guard every step:
(1)~\texttt{empty\_grasp} (aborts after closing if fingers shut empty),
(2)~\texttt{proprio\_slip} (debounced gripper state machine \texttt{OPEN} $\to$ \texttt{CLOSING} $\to$ \texttt{HELD}/\texttt{EMPTY\_CLOSED} $\to$ \texttt{LOST}, exempt during \texttt{push} or closed-loop VLA skills), and
(3)~\texttt{proprio\_stall} (rotation-aware stall detection requiring both negligible translation \emph{and} negligible quaternion rotation, preventing false aborts during wrist reorientation).

\paragraph{Tier 2: Lightweight Visual Spotter (\texttt{PASS}/\texttt{ABORT}) and Programmable Guidance.}
To target failures that encoders cannot observe (wrong object, missed grasp, obstacle collision, or failed release), a sub-second lightweight VLM Spotter (\texttt{glm-5-3-flash} low at ${\sim}0.6\,\text{s}$/call on RGB-D milestones, or local \texttt{BAAI/RoboBrain2.0-7B} at $0.70\,\text{s}$/call on pure-RGB 4-frame windows) evaluates the active action's pre-execution \texttt{intent\_brief} $b_j$, dual-view RGB frames, and optional Slow-provided natural-language \texttt{spotter\_guidance} $\mathcal{G}_w$ (allowing $\pi_{\text{slow}}$ to specialize a frozen Spotter without fine-tuning).
Every VLM backend maps onto one canonical \texttt{PASS}/\texttt{ABORT} interface (serializing constrained JSON $\{\texttt{PASS}, \texttt{FAIL}, \texttt{UNKNOWN}\}$ on RGB-D milestones or 1-token $\{\texttt{GO}, \texttt{NEXT}, \texttt{ABORT}\}$ / $\{\texttt{GO}, \texttt{STOP}\}$ on pure RGB; exact mapping in Appendix~\ref{app:impl}): \texttt{PASS} continues silently (with uncertain/\texttt{UNKNOWN} frames defaulting to \texttt{PASS} to prevent false aborts, trading off conservatism against false negatives as discussed in Section~\ref{sec:limitations}), while \texttt{ABORT} halts immediately and wakes $\pi_{\text{slow}}$ with $r_j$ and $Q_w[j+1:]$.
Polling schedules, cloud hedged workers ($K=2$), and simulator checkpoint pausing vs.\ real-robot asynchronous braking (Eq.~\eqref{eq:braking}) are documented in Appendix~\ref{app:impl}.

\subsection{Modular Perception and Policy Plugin Interface}
\label{sec:modular_plugins}
A key architectural property of FlashRUA is that its preemptible 7D \texttt{OSC\_POSE} queue executor and two-tier monitoring are \emph{executor-agnostic} to how 3D targets or low-level sub-skills are sourced (plugins alter target geometry, horizons, and failure profiles while sharing the exact same guarded control loop).
All LIBERO-PRO and Standard LIBERO configurations share a byte-identical \emph{core system prompt} (verified by SHA-256) and toggle optional modules purely via additive interface lines appended to the prompt (Table~\ref{tab:plugin_contract}):
0-control-step RGB-D probing (\texttt{probe\_depth}, zero external vision weights), shared \texttt{sam3.pt} segmentation (\texttt{segment}/\texttt{segment\_point}), Contact-GraspNet 6D grasp proposals (\texttt{grasp}), and frozen \texttt{pi05\_libero} chunked queue actions (\texttt{vla\_pick}/\texttt{vla\_skill}).
Crucially, every blindfolded 6D pose primitive (\texttt{move\_to\_pose}, \texttt{move\_to\_axes}, \texttt{move\_to\_frame}) executes strictly through the unmodified 7D \texttt{OSC\_POSE} velocity loop without IK or joint-controller switching:
\begin{equation}
    v_t = \text{clip}\big(k_p (p^* - p_t)\big), \qquad \omega_t = \text{clip}\big(k_r\,\text{Log}(R^* R_t^\top)\big), \qquad u_t = (v_t, \omega_t, g),
    \label{eq:osc_law}
\end{equation}
signaling same-cycle \texttt{NEXT} via \texttt{mark\_reached()} once $(p_t, R_t)$ converges to $(p^*, R^*)$.
Low-level plugin geometry details (hollow-container $\text{mid}(p_5, p_{95})$ centroiding, Contact-GraspNet Panda jaw alignment $R_z(-90^\circ)$, and \texttt{vla\_pick} liftoff thresholds) are documented in Appendix~\ref{app:impl}.

\begin{table}[htbp]
\centering
\caption{\textbf{Modular plugin contract over FlashRUA's shared 7D \texttt{OSC\_POSE} queue executor.} Every toggle preserves the unmodified 7D \texttt{OSC\_POSE} control interface, same-cycle proprioceptive \texttt{NEXT}/\texttt{ABORT}, and byte-identical core system prompt (SHA-256 verified) plus the listed additive interface lines.}
\label{tab:plugin_contract}
\small
\resizebox{\linewidth}{!}{%
\begin{tabular}{lllll}
\toprule
Plugin Toggle & External Weights & Prompt Delta & Added Query / Queue Interface & Guarded Execution Layer \\
\midrule
Pure RGB (No Depth) & None & Base (RGB) & AST-lifted 6-DoF primitives + \texttt{landmarks.json} & Same-cycle \texttt{NEXT}/\texttt{ABORT} + Visual Spotter \\
No SAM3 (RGB-D) & None & Base (RGB-D) & 0-step \texttt{probe\_depth} + 6D pose primitives & Same-cycle \texttt{NEXT}/\texttt{ABORT} + Visual Spotter \\
+ SAM3 (Shared) & \texttt{sam3.pt} & Base (13 lines) & 0-step \texttt{segment}/\texttt{segment\_point}, $\text{mid}(p_5,p_{95})$ & Same-cycle \texttt{NEXT}/\texttt{ABORT} + Visual Spotter \\
+ GraspNet & Contact-GraspNet & Base + 1 line & 0-step \texttt{grasp} + \texttt{move\_to\_frame} ($R_z(-90^\circ)$) & Same-cycle \texttt{NEXT}/\texttt{ABORT} + Visual Spotter \\
+ Frozen VLA & \texttt{pi05\_libero} & Base + 7 lines & Preemptible \texttt{vla\_pick} (2.5\,cm \texttt{NEXT}) / \texttt{vla\_skill} & Same-cycle \texttt{NEXT}/\texttt{ABORT} + Visual Spotter \\
\bottomrule
\end{tabular}}
\end{table}

\begin{algorithm}[htbp]
\caption{FlashRUA Execution Loop (Slow-Early Calibration and Fast-Late Action Queue)}
\label{alg:ruastop}
\begin{algorithmic}[1]
\REQUIRE Task instruction $\ell$, initial Action Library $\mathcal{V}_0$ ($\emptyset$ or $\mathcal{V}^*$), Slow Planner $\pi_{\text{slow}}$, Quick Spotter $\pi_{\text{stop}}$
\STATE Reset environment; observe $o_0$; initialize $\mathcal{M}_0 \leftarrow \emptyset$, $\mathcal{H}_0 \leftarrow \emptyset$, $\mathcal{G}_0 \leftarrow \emptyset$, wakeup $w \leftarrow 0$
\WHILE{episode not done}
    \STATE Query Slow Planner $(Q_w, \Delta\mathcal{M}_w, \mathcal{G}_w) \sim \pi_{\text{slow}}(\mathcal{V}_w, \mathcal{M}_w, \ell, \mathcal{H}_w, o_w)$ (optionally preceded by 0-step \texttt{perceive} when RGB-D plugins are enabled)
    \STATE Update spatial memory $\mathcal{M}_{w+1} \leftarrow \mathcal{M}_w \cup \Delta\mathcal{M}_w$; initialize $\mathcal{V}_{w+1} \leftarrow \mathcal{V}_w$ and register any batch primitives into $\mathcal{V}_{w+1}$
    \IF{$Q_w = \texttt{done}$}
        \STATE \textbf{break}
    \ENDIF
    \FOR{each queued item $q_j = (a_j, \theta_j, \phi_j, b_j, \gamma_j)$ in $Q_w$}
        \STATE Retrieve $f_j$ from $\mathcal{V}_{w+1}$ (\texttt{select}) or AST-validate and compile $a_j.\text{body\_code}$ (\texttt{gen\_action})
        \STATE Run blindfolded $f_j(\theta_j)$ in an isolated run context with same-cycle proprioceptive \texttt{NEXT}/\texttt{ABORT} and optional continuous $\pi_{\text{stop}}(\cdot, \mathcal{G}_w)$
        \STATE Collect receipt $r_j = (o_{\text{stop}}, q_{\text{stop}}, H_j, \text{reason}_j)$; if \texttt{gen\_action} succeeded, lift $\mathcal{L}(f_j)$ into $\mathcal{V}_{w+1}$
        \IF{$\text{reason}_j \in \{\texttt{NEXT}, \texttt{completed}\}$ or ($\phi_j = \texttt{hold}$ and $\text{reason}_j = \texttt{budget}$ and not \texttt{empty\_grasp})}
            \IF{$\gamma_j = \texttt{spotter}$ and $\texttt{verify\_keyframe}(o_{\text{stop}}, b_j) = \texttt{ABORT}$}
                \STATE \textbf{break} (wake $\pi_{\text{slow}}$ with $r_j$ and $Q_w[j+1:]$)
            \ELSIF{$\gamma_j = \texttt{slow}$}
                \STATE \textbf{break} (planned calibration wakeup)
            \ENDIF
            \STATE \textbf{continue} to $q_{j+1}$ without waking $\pi_{\text{slow}}$
        \ELSE
            \STATE \textbf{break} (preempted by \texttt{ABORT} / same-cycle reflex; return $r_j$ and $Q_w[j+1:]$ to $\pi_{\text{slow}}$)
        \ENDIF
    \ENDFOR
    \STATE Append executed receipts to $\mathcal{H}_{w+1}$; set $o_{w+1} \leftarrow r_{\text{last}}.o_{\text{stop}}$; advance $w \leftarrow w + 1$
\ENDWHILE
\end{algorithmic}
\end{algorithm}

\subsection{Innovation 4 (Part II): Queue-Level Distillation and Intra-Queue Fault-Span RL (PAP-GRPO)}
\label{sec:posttrain_rl}
Distinct from the strictly training-free harness above, we test whether the exact same JSON queue executor supports distilling and RL-tuning a compact local 7B VLM (\texttt{RoboBrain2.0-7B}, which scores $0.0\%$ zero-shot on randomized layouts).
This optional learning pipeline uses \emph{asymmetric privileged-teacher-to-RGB supervision} during training (Algorithm~\ref{alg:pap_grpo}): simulator state is accessed solely by the Stage-1 training teacher and Stage-3 training reward function, whereas the fine-tuned 7B student policy is strictly deployment-time non-privileged (consuming only dual-view RGB and encoder proprioception, with no simulator state or \texttt{landmarks.json}).

\paragraph{Stage 1: Perturbation-Augmented Privileged-Teacher Data Generation.}
Across deterministically randomized Tower of Hanoi training layouts (seeds disjoint from held-out evaluation), a simulator-assisted scripted teacher generates full-horizon Action Queues over the converged six-primitive library (\texttt{transit\_to}, \texttt{move\_to}, \texttt{move\_delta}, \texttt{descend\_until\_contact}, \texttt{close\_gripper\_hold}, \texttt{open\_gripper\_hold}).
At each call, the teacher reads simulator tower assignments and disk poses, recursively solves the remaining puzzle (first placing any held disk onto an admissible peg), and outputs a \texttt{thought} trace (containing target geometry estimates \texttt{table\_z}, peg coordinates, and tower stacks) followed by the JSON queue.
During training, cross-entropy covers all assistant tokens (including these distilled geometry \texttt{thought} targets, so the student learns to infer 3D coordinates directly from RGB images at deployment time without any simulator access).

To expose the student to realistic interruption and recovery states rather than clean single-call trajectories alone, we inject vertical pick perturbations on the first pick target of selected turns.
Before filtering, each episode samples the number of perturbed turns $k$ as $k=0$ (probability $0.50$), $k=1$ ($0.35$), or $k \in \{2,3\}$ uniformly ($0.15$ combined).
For $k$ scheduled perturbations, turn $j \le k$ adds a vertical offset of
\begin{equation}
    \Delta z_{k,j} = 22 + 8(k - j) + \mathcal{U}(0, 5)\,\text{mm},
    \label{eq:sft_perturb}
\end{equation}
except during held-disk recovery.
Every proposed queue executes in MuJoCo with the frozen base \texttt{RoboBrain2.0-7B} visual Spotter (served in a separate process) and same-cycle proprioceptive checks; only strict zero-violation completed episodes are retained (keeping failed recovery turns inside the multi-turn history; corpus statistics in Appendix~\ref{app:impl}, where nonterminal stops are dominated by proprioceptive slip recovery).

\paragraph{Stage 2: Multi-Turn Visual-Spatial SFT.}
Starting from base \texttt{RoboBrain2.0-7B}, we apply LoRA ($r=32$, $\alpha=64$) to ViT self-attention and LLM attention/FFN projections while unfreezing the vision-language projector (\texttt{visual.merger}) in full so the student calibrates metric 3D coordinates directly from RGB observations.
Standard cross-entropy loss covers all assistant turns in each multi-turn dialogue (including proposed queues on turns that stopped early), yielding $\pi_{\text{sft}}$ (training schedule in Appendix~\ref{app:impl}).

\paragraph{Stage 3: Online Queue-Level RL (PAP-GRPO).}
To optimize the planner directly on its own closed-loop executions without corrupting Stage-2 visual calibration, we merge the full SFT weights into a frozen reference policy $\pi_{\text{ref}} = \pi_{\text{sft}}$ and attach a fresh language-only LoRA adapter ($r=32$, $\alpha=64$) for online RL.
At each RL step, worker GPUs sample $G=8$ parallel rollouts per training layout under the frozen visual Spotter and same-cycle reflexes; only active groups where all $G$ rollouts are valid and reward standard deviation $\sigma_g > 10^{-6}$ contribute policy gradients (across all 60 steps, 3,360/3,360 rollouts are valid with 0 malformed-drop steps, and 370/420 groups are active while the remaining 50/420 have $\sigma_g \le 10^{-6}$; cluster setup in Appendix~\ref{app:impl}).

\emph{Legality-Gated Analytical Time-Proxy Reward.}
For a trajectory $\tau$ using $W \equiv N_{\text{wake}}$ planner calls, $N_{\text{tok}} = \sum_{w=1}^{W} D_w$ generated output tokens, and $S$ simulation steps, we instantiate an analytical end-to-end time proxy (in seconds, with $t_{\text{wake}}=30\,\text{s}$, $t_{\text{tok}}=0.025\,\text{s}$, $t_{\text{step}}=0.05\,\text{s}$):
\begin{equation}
    T_{\text{proxy}}(\tau) = 30\,W + 0.025\,N_{\text{tok}} + 0.05\,S.
    \label{eq:time_proxy}
\end{equation}
Let $M$ count non-hold actions whose \texttt{intent} has fewer than three characters, $I$ count invalid queues, and $P_{\max} \in [0,1]$ denote peak recorded progress, where progress at legal tower states is $\Phi = 1 - d/7$ for shortest remaining move count $d$.
Every trajectory is scored by a structurally legality-gated reward:
\begin{equation}
    R(\tau) =
    \begin{cases}
        -1, & \text{if rule violations } > 0, \\
        1.5 + \dfrac{1.5}{1 + T_{\text{proxy}}(\tau)/150} - \min(0.5,\, 0.05 M), & \text{on strict success}, \\
        \max(-0.5,\; 0.8 P_{\max} - 0.1 I), & \text{otherwise},
    \end{cases}
    \label{eq:rl_reward}
\end{equation}
where strict success additionally requires zero off-peg placements (so reaching the goal peg with an off-peg excursion still falls into the non-strict branch).
This hierarchy enforces $\text{strict success} > \text{legal partial progress} > \text{rule violation}$ regardless of episode speed.

\emph{Intra-Queue Fault-Span Credit Assignment and On-Policy Update.}
Within each layout group $g$ of $G=8$ rollouts, we compute group-standardized trajectory advantage $\bar{A}_i = (R_i - \bar{R}_g) / (\sigma_g + 10^{-6})$ and assign every assistant token in planner turn $w$ the turn-shaped advantage
\begin{equation}
    A_{iw} = \bar{A}_i + 0.25\,\Delta\Phi_{iw},
    \label{eq:turn_adv}
\end{equation}
where $\Delta\Phi_{iw}$ is the turn's legal progress increment.
When a runtime fault (\texttt{empty\_grasp}, \texttt{proprio\_slip}, \texttt{spotter\_abort}, \texttt{error}, or \texttt{monitor\_error}) or rule violation halts execution at queue item $q_{j^*}$, we parse the character span $[c_{\text{start}}, c_{\text{end}})$ of the $j^*$-th JSON action object in the assistant response and map it via tokenizer \texttt{offset\_mapping} to token indices $\mathcal{M}_{j^*}$, overwriting their advantages with
\begin{equation}
    A_{iw,m} \leftarrow \min(A_{iw},\, 0) - \delta_{\text{abort}} \quad (\forall m \in \mathcal{M}_{j^*}), \qquad \delta_{\text{abort}} = 0.1.
    \label{eq:pap_credit}
\end{equation}
Intuitively, when subsequent replanning rescues an episode and yields $A_{iw} > 0$, standard turn-level GRPO would reinforce the halted action item $q_{j^*}$; taking $\min(A_{iw}, 0) - \delta_{\text{abort}}$ guarantees strictly negative credit on the halted item $q_{j^*}$ regardless of final outcome while preserving positive credit on cleanly executed prefixes in the same turn (a heuristic localization to the stopped item rather than full upstream causal attribution).
All other assistant tokens—including clean prefixes and unexecuted suffixes—retain $A_{iw}$ (if malformed JSON prevents span matching, all tokens retain $A_{iw}$).
Because we take exactly one strictly on-policy gradient step per fresh rollout batch ($\pi_{\text{old}} = \pi_\theta$, so the importance ratio is identically $1$), PPO ratio clipping is omitted in the per-token GRPO objective:
\begin{equation}
\begin{aligned}
    \mathcal{L}_{\text{PAP-GRPO}}(\theta) = \frac{1}{|\mathcal{B}_{\text{act}}|} \sum_{i \in \mathcal{B}_{\text{act}}} \frac{1}{|\mathcal{T}_i|} \sum_{(w,m) \in \mathcal{T}_i} \Big( &-A_{iw,m}\log\pi_\theta(y_{iw,m} \mid x_{iw}, y_{iw,<m}) \\
    &+ \beta_{\text{KL}}\big(e^{z_{iw,m}} - z_{iw,m} - 1\big) \Big),
\end{aligned}
    \label{eq:pap_grpo}
\end{equation}
where $\mathcal{B}_{\text{act}}$ is the set of trajectories from active groups across ranks, $\mathcal{T}_i$ indexes assistant target tokens of trajectory $i$ (giving every trajectory equal weight), $\beta_{\text{KL}} = 0.04$, and $z_{iw,m} = \text{clip}\big(\log\pi_{\text{ref}} - \log\pi_\theta,\, -10,\, 10\big)$.
Parameters update via AdamW with fixed learning rate $5 \times 10^{-6}$ and gradient norm clipping at $1.0$, dropping trailing dialogue pairs if a rollout exceeds 16,384 tokens.

\begin{algorithm}[t]
\caption{FlashRUA Post-Training and Online Queue-Level RL (Multi-Turn SFT $\to$ Online PAP-GRPO)}
\label{alg:pap_grpo}
\begin{algorithmic}[1]
\REQUIRE Base VLM $\pi_0$, training seeds $\mathcal{S}_{\text{train}}$, visual Spotter $\pi_{\text{stop}}$, RL steps $T_{\text{RL}}=60$, workers $N_{\text{gpu}}=7$, group size $G=8$
\STATE \textbf{Stage 1 (Perturbed Multi-Turn Data Gen):} On $\mathcal{S}_{\text{train}}$, roll out a scripted full-horizon teacher with scheduled pick-height perturbations (Eq.~\eqref{eq:sft_perturb}) under live $\pi_{\text{stop}}$ and same-cycle reflexes; keep 5,000 strict zero-violation multi-turn episodes (preserving failed turns and recovery replans).
\STATE \textbf{Stage 2 (Multi-Turn SFT):} Fine-tune $\pi_0$ with unfrozen \texttt{visual.merger} and ViT/LLM LoRA ($r=32, \alpha=64$) via assistant-token cross-entropy for 3 epochs (468 updates) to obtain $\pi_{\text{sft}}$.
\STATE \textbf{Stage 3 (Online PAP-GRPO Init):} Merge $\pi_{\text{sft}}$ into frozen $\pi_{\text{ref}}$; freeze vision stack and attach LLM-only LoRA ($r=32, \alpha=64$) as $\pi_\theta$.
\FOR{step $= 1, \dots, T_{\text{RL}}$}
    \STATE On each of $N_{\text{gpu}}=7$ ranks, sample seed $s_r \in \mathcal{S}_{\text{train}}$ and collect $G=8$ parallel rollouts $\{\tau_{r,i}\}_{i=1}^G$ under live $\pi_{\text{stop}}$ and same-cycle reflexes; score each $\tau_{r,i}$ via Eqs.~\eqref{eq:time_proxy}--\eqref{eq:rl_reward}.
    \STATE Retain rank group $r$ in $\mathcal{B}_{\text{act}}$ iff all $G$ rollouts are trainable and $\sigma_r > 10^{-6}$; compute group advantages $A_{iw}$ (Eq.~\eqref{eq:turn_adv}).
    \STATE For each turn halted by a fault or rule violation at locatable item $q_{j^*}$, overwrite $q_{j^*}$'s token span with $\min(A_{iw},0) - 0.1$ (Eq.~\eqref{eq:pap_credit}).
    \STATE Take one equal-trajectory-weight on-policy update on Eq.~\eqref{eq:pap_grpo} ($\beta_{\text{KL}}=0.04$, $\text{lr}=5\times 10^{-6}$, grad-clip $1.0$) and hot-reload updated LoRA weights into SGLang workers.
\ENDFOR
\end{algorithmic}
\end{algorithm}
\FloatBarrier

\section{Experimental Setup}
\label{sec:setup}

We structure our evaluation around three research questions—\textbf{RQ1} (benchmark effectiveness and plugin modularity on LIBERO-PRO / Standard LIBERO), \textbf{RQ2} (\emph{slow-early, fast-late} wakeup compression and pure-RGB transfer), and \textbf{RQ3} (scaling down to a compact local 7B planner via SFT + PAP-GRPO)—summarized across all five study families in Table~\ref{tab:eval_matrix}.
Full hardware thresholds, optimizer schedules, and reproducibility trace schemas are documented in Appendix~\ref{app:impl}.

\begin{table}[htbp]
\centering
\caption{\textbf{Unified executor protocol vs.\ per-study instantiation matrix.} All five studies share the unmodified 7D \texttt{OSC\_POSE} queue executor, same-cycle proprioceptive \texttt{NEXT}/\texttt{ABORT} control, and lightweight visual Spotter preemption, while varying sensing, primitive source, planner/Spotter mode, and training regime.}
\label{tab:eval_matrix}
\resizebox{\linewidth}{!}{%
\begin{tabular}{lllllll}
\toprule
RQ / Sec. & Benchmark (Scale) & Part & Sensing & Primitives & Slow Planner(s) & Spotter / Clock \\
\midrule
RQ1 (\ref{sec:res_pro}) & LIBERO-PRO (80) \& LIBERO (40) & I (Harness) & 512\,px RGB-D & 6D pose + toggles & DeepSeek-V4.1, Kimi-K3.1 & Event (\texttt{glm-5-3-flash}) / sim-p. \\
RQ2 (\ref{sec:res_hanoi}) & Sim.\ 3-Disk Hanoi (5 gens) & I (Harness) & 256\,px RGB & $\mathcal{V}_0=\emptyset$, AST + \texttt{landmarks} & Gemini-4-Argon & 4-Frame (\texttt{RoboBrain2.0-7B}) / sync \\
RQ2 (\ref{sec:res_hanoi}, \ref{app:cross}) & \texttt{libero\_10} + RoboSuite (5) & I (Harness) & 256\,px RGB & $\mathcal{V}_0=\emptyset$, AST + \texttt{landmarks} & Gemini-4-Argon & 4-Frame (\texttt{RoboBrain2.0-7B}) / sync \\
RQ2 (\ref{sec:res_hanoi}, \ref{app:spatial}) & \texttt{libero\_spatial} ($m=1$, 10) & I (Harness) & 256\,px RGB & $\mathcal{V}_0=\emptyset$, AST (no queue) & \texttt{gpt-6.2-astra} & Cloud vs.\ \texttt{RoboBrain2.0-7B} / sync \\
RQ3 (\ref{sec:res_rl}) & Rand.\ Hanoi (84 held-out) & II (7B SFT+RL) & 256\,px RGB & Fixed 6-prim $\mathcal{V}^*$ & \texttt{RoboBrain2.0-7B} (SFT/RL) & Frozen \texttt{RoboBrain2.0-7B} / sync \\
\bottomrule
\end{tabular}}
\end{table}

\paragraph{Deployment Contract and Standardized Metrics.}
At evaluation/deployment time across all studies, FlashRUA uses unmodified 7D \texttt{OSC\_POSE} control with zero ground-truth 3D object poses, zero ground-truth masks, zero live task-grader feedback, zero cross-episode memory, and zero task-specific evaluation scripts (in Part~II, simulator state is accessed solely by the Stage-1 training teacher).
Throughout Section~\ref{sec:results}, \emph{Planner Calls / Wakeups} ($N_{\text{wake}}$) counts $\pi_{\text{slow}}$ invocations, \emph{Executed Actions} ($N_{\text{act}}$) counts dispatched micro-actions that began execution, \emph{Control Steps} ($S$) counts 20\,Hz 7D \texttt{OSC\_POSE} steps, and \emph{Runtime Monitor Errors} counts Spotter timeouts/crashes/parse errors (distinct from visual precision/recall).

\paragraph{Benchmarks and Protocols.}
(1)~\textbf{LIBERO-PRO \& Standard LIBERO (RQ1):}
\emph{Standard LIBERO} covers the 4 original unperturbed suites (\texttt{Spatial}, \texttt{Object}, \texttt{Goal}, \texttt{Long10}; 10 tasks each, 40 tasks total, \texttt{state=1}, \texttt{seed=1});
\emph{LIBERO-PRO} (v1) applies \texttt{Swap} and \texttt{Task} perturbations to all 4 suites (20 tasks/suite, 80 tasks total, evaluated at frozen held-out \texttt{state=2}, \texttt{seed=7}; \texttt{state=0,1} served strictly for development).
All runs enforce 20\,Hz 7D \texttt{OSC\_POSE}, 10 excluded settling steps, strict per-suite step caps (220/280/300/520), first-success termination, 100-call / 1800\,s sim-paused budgets, SHA-256 verified base prompts, automated trace auditing, and deterministic offline MuJoCo replay.
For direct same-machine reference, we run unmodified official Fast-RUA~\cite{fastrua2026} with identical \texttt{sam3.pt}, RGB-D, step caps, and \texttt{state=2} across all 80 LIBERO-PRO tasks (supplying official HuggingFace initial states for the 3 tasks omitted from Fast-RUA's bundled pip package; 0 errors across 160 episodes) and Standard LIBERO.
(2)~\textbf{Pure-RGB Mechanism \& Transfer Studies (RQ2):}
Depth, segmentation, grasp networks, and VLAs are disabled entirely ($256\times 256$ dual RGB + encoder proprioception) across physics-based MuJoCo 3-disk Tower of Hanoi (1000-step cap), 5 representative \texttt{libero\_10} / RoboSuite 1.4.1 tasks (500--520 steps, \texttt{vel\_clip=0.65}), and all 10 \texttt{libero\_spatial} tasks ($m=1$, 400 steps, \texttt{vel\_clip=0.9}; baseline definitions in Appendix~\ref{app:impl}).
(3)~\textbf{Local 7B Post-Training \& Online PAP-GRPO (RQ3):}
We evaluate base \texttt{RoboBrain2.0-7B}, 5,000-episode teacher-to-RGB multi-turn SFT, and 60-step on-policy PAP-GRPO (\texttt{RL-60}) across 84 held-out randomized Tower of Hanoi layouts (\texttt{seed=13..96}, disjoint from all SFT/RL training seeds) under strict zero-violation physics verification, greedy decoding, frozen \texttt{RoboBrain2.0-7B} visual Spotter, $\le 8$ calls, and 1,400 steps (full corpus and cluster details in Appendix~\ref{app:impl}).

\FloatBarrier
\section{Experimental Results}
\label{sec:results}

\subsection{RQ1 (Part I): Large-Scale LIBERO-PRO and Standard LIBERO Evaluation}
\label{sec:res_pro}
\begin{figure}[t]
\centering
\includegraphics[width=0.78\linewidth]{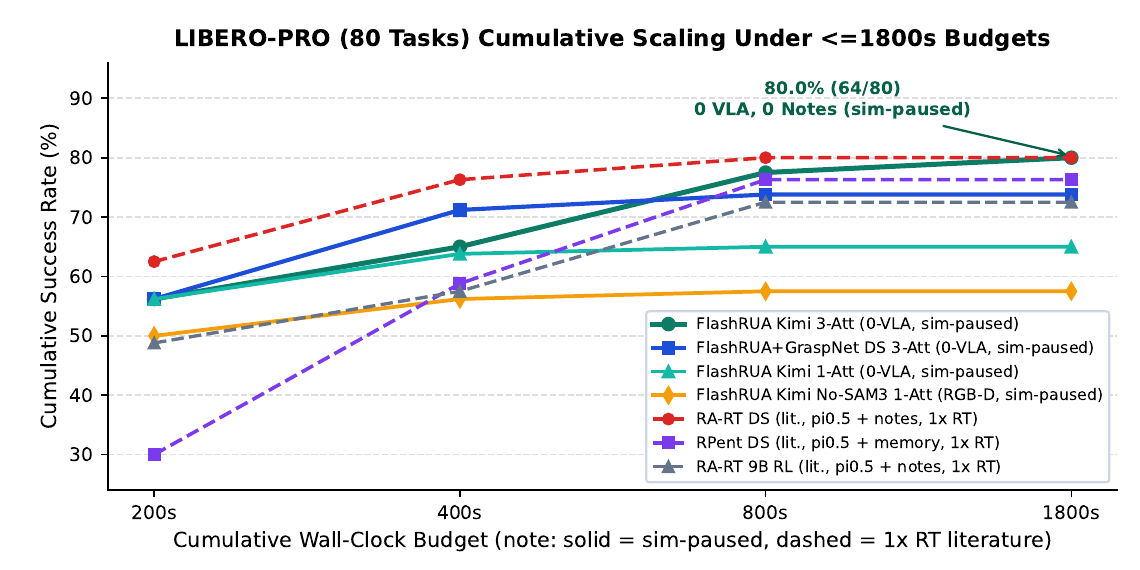}
\caption{\textbf{Cumulative $\le$1800\,s scaling on LIBERO-PRO (80 tasks).} Solid curves show zero-VLA, zero-notes FlashRUA under sim-paused evaluation (reaching 80.0\% in 3 attempts); dashed curves show 1$\times$ real-time literature trajectories~\cite{rart2026} (plotted separately for context).}
\label{fig:libero_pro}
\end{figure}

Table~\ref{tab:libero_system} positions FlashRUA against published baselines grouped by training regime on LIBERO-PRO (80 tasks, \texttt{state=2}) and Standard LIBERO (40 tasks, \texttt{state=1}), Table~\ref{tab:libero_controlled} isolates our 7 internal FlashRUA plugin/Spotter configurations per suite (560 single-attempt episodes, 0 errors), and Figure~\ref{fig:libero_pro} plots cumulative $\le$1800\,s time-scaling curves.
All 560 FlashRUA single-attempt episodes, 108 multi-attempt follow-ups, and 80 Standard LIBERO FlashRUA episodes pass automated trace auditing (0 schema/budget violations) and deterministic offline MuJoCo replay; all 160 same-machine official Fast-RUA LIBERO-PRO episodes and 40 Standard LIBERO episodes complete with zero runtime errors.

\begin{enumerate}
    \item \emph{Strict-step single-attempt standing and separate 3-attempt operational scaling (Table~\ref{tab:libero_system}, Group~I; Figure~\ref{fig:libero_pro}).}
    Under strict 220--520-step 7D \texttt{OSC\_POSE} single-attempt control, FlashRUA attains the highest success rate among the listed pure zero-shot baselines under the same protocol: \textbf{65.0\%} on Kimi-K3.1 (paired $+27.5$\,pp [95\% bootstrap CI: $+15.0, +40.0$], $+28/-6$, exact McNemar $p=0.00020$ vs.\ same-machine official Fast-RUA's 37.5\%) and 53.8\% on DeepSeek-V4.1 ($+16.2$\,pp [$+3.8, +28.7$], $+21/-8$, $p=0.024$; matched 60-task non-Long averages of 68.3\%/58.3\% vs.\ cold-start CaAP's 49.6\%/53.9\%~\cite{caap2026}).
    Auditing all 129 single-attempt failures across our shared-SAM3 Spotter arms shows that 100\% exhaust the strict 220--520 control-step cap while leaving 1,300--1,590\,s of the 1,800\,s budget unused.
    Separately from single-attempt executor SR, allowing up to 3 sim-paused attempts within $\le$1,800\,s (still with zero LIBERO training, zero VLA, zero task notes, and zero memory) progresses per attempt from 65.0\% (Att.~1, 52/80) $\to$ 76.2\% (Att.~$\le 2$, $+9$) $\to$ \textbf{80.0\%} [70.0, 87.3] (Att.~$\le 3$, $+3$; 64/80; mean 1.23 attempts/win, median 1.0; Long10 14/20) on Kimi and from 57.5\% (46/80) $\to$ 66.2\% ($+7$) $\to$ 73.8\% [63.2, 82.1] ($+6$; 59/80; mean 1.32 attempts/win, median 1.0) on DeepSeek + GraspNet.
    Because sim-paused 3-attempt evaluation differs in clock model from 1$\times$ real-time asynchronous VLA+notes systems (RA-RT 80.0\%, RPent 76.3\%, RA-RT 9B 72.5\%~\cite{rart2026,zhang2026harnessvla}) and from unconstrained 10,000-step / 6\,h modified-controller protocols (ORA 87.5\% with hot-swapped \texttt{JOINT\_POSITION} + cuRobo V2~\cite{ora2026v01}; RPent 92.2\%~\cite{zhang2026harnessvla}), those literature results are isolated into Groups~II--IV strictly as context.
    \item \emph{Modular VLA integration: in-distribution gain vs.\ OOD step-budget failure mode (Table~\ref{tab:libero_system}, Groups~II--III).}
    Standalone frozen \texttt{pi05\_libero}~\cite{black2024pi0} drops $-68.8$\,pp from Standard LIBERO (95.0\%) to OOD LIBERO-PRO (26.2\%; few-shot \texttt{pi05-libero-sft}: 70.0\% / 13.8\%).
    On Standard LIBERO (40 tasks), attaching frozen \texttt{pi05\_libero} to DeepSeek FlashRUA produces an observed lift from 55.0\% to \textbf{70.0\%} [54.6, 81.9] (paired $+15.0$\,pp [$-2.5, +32.5$], $+10/-4$, exact McNemar $p=0.180$ vs.\ base FlashRUA; $+20.0$\,pp [$+0.0, +40.0$], $+13/-5$, $p=0.096$ vs.\ same-machine Fast-RUA's 50.0\%) while cutting winning planner calls to \textbf{2.9} (65.0\% solved within 200\,s).
    Conversely, blindly invoking \texttt{vla\_skill(140..200)} on Turn~1 of OOD LIBERO-PRO consumes over half the step cap and degrades DeepSeek to 46.2\% (52.5\% few-shot); in a 16-task \texttt{state=1} development diagnostic, confining VLA to a bounded 3D-first fallback (\texttt{vla\_pick} with same-cycle 2.5\,cm lift \texttt{NEXT} + 6-step empty-grasp abort) raises success from 43.8\% to 68.8\% on both planners.
    \item \emph{Controlled per-suite plugin and Spotter effects (Table~\ref{tab:libero_controlled}).}
    Holding hardware, RGB-D observations, step caps, and \texttt{state=2} initial states fixed across all 560 FlashRUA episodes isolates four modular behaviors:
    (a)~with \emph{zero external vision weights} (\emph{No SAM3}, calibrated RGB-D only), Kimi already reaches 57.5\% (3.5 calls/win; paired $+20.0$\,pp [$+6.2, +32.5$], $+24/-8$, $p=0.0070$ over same-machine SAM3-equipped Fast-RUA), whereas DeepSeek gains $+25.0$\,pp when SAM3 is enabled;
    (b)~on Kimi, SAM3 primarily boosts multi-object recognition (\texttt{Object}) and long-horizon \texttt{Long10} while reducing calls to 8.0/ep;
    (c)~Contact-GraspNet improves geometric pick-and-place (\texttt{Spatial} up to 80--85\%, \texttt{Goal} up to 60\% on Kimi, 70.0\% across the 60 non-Long tasks; paired $+20.0$\,pp [$+6.2, +33.8$], $p=0.0090$ on DeepSeek vs.\ Fast-RUA) at a modest trade-off on cluttered multi-stage \texttt{Long10}; and
    (d)~across all 480 Spotter-enabled episodes (6 arms, 769 total visual checks, 1.60 calls/ep, 0 runtime parse errors), verdicts break down into 78.4\% \texttt{PASS} (603), 19.1\% \texttt{ABORT} (147), and only 2.5\% \texttt{UNKNOWN} abstention (19)—with 91.2\% of \texttt{ABORT} triggers targeting encoder-invisible visual anomalies (\texttt{OBJECT\_OUTSIDE\_TARGET} 79, \texttt{TARGET\_NOT\_REACHED} 27, \texttt{OBJECT\_STILL\_HELD} 16, \texttt{WRONG\_OBJECT} 12, vs.\ \texttt{EMPTY\_GRASP} 11 and \texttt{OBJECT\_DROPPED} 2)—lifting DeepSeek \texttt{Goal} by $+10$\,pp over \emph{Open-Loop} while both share our same-cycle proprioceptive layer.
\end{enumerate}

\begin{table}[htbp]
\centering
\caption{\textbf{Main system-level comparison against published baselines on LIBERO-PRO (80 perturbed tasks) and Standard LIBERO (40 unperturbed tasks).} Rows are grouped by training regime (\textbf{Training}: \emph{None} = pure zero-shot harness; \emph{Frozen VLA} = zero-shot planner + frozen $\pi_{0.5}$; \emph{LIBERO SFT+RL} = post-trained planner + frozen VLA). Checkmarks (\checkmark/$\times$) mark external plugins and privileges (\textbf{SAM3}, \textbf{GraspNet}, \textbf{VLA}, cross-episode \textbf{Mem.}/notes, clean-scene \textbf{Rst.}). Rightmost columns report task success rate (SR, \%).}
\label{tab:libero_system}
\resizebox{\linewidth}{!}{%
\begin{tabular}{lllccccc|lcc}
\toprule
Method (System Type) & Planner & Training & SAM3 & Grasp & VLA & Mem. & Rst. & Protocol & LIBERO-PRO SR (\%) & Standard LIBERO SR (\%) \\
\midrule
\multicolumn{11}{l}{\emph{Group I: Pure Zero-Shot Harnesses (Zero LIBERO Training, Zero VLA)}} \\
VIA (zero-shot VLM baseline)~\cite{rart2026} & DS-V4.1 & None & -- & $\times$ & $\times$ & $\times$ & $\times$ & $\le$1800\,s (1$\times$ RT) & 18.8 & 20.0 \\
Fast-RUA (official 3D harness)\textsuperscript{*}~\cite{fastrua2026} & DS-V4.1 & None & \checkmark & $\times$ & $\times$ & $\times$ & $\times$ & 220--520 st. & 37.5 & 50.0 (20.6c) \\
CaAP (adaptive code policy)~\cite{caap2026} & DS-V4.1 & None & \checkmark\textsuperscript{a} & $\times$ & $\times$ & $\times$ & $\times$ & Cold-Start & 49.6 / 53.9\textsuperscript{b} & -- \\
\textbf{FlashRUA (Ours, No SAM3)} & Kimi-K3.1 & None & $\times$ & $\times$ & $\times$ & $\times$ & $\times$ & 220--520 st. & 57.5 & -- \\
\textbf{FlashRUA (Ours, 1-Attempt)} & DS-V4.1 & None & \checkmark & $\times$ & $\times$ & $\times$ & $\times$ & 220--520 st. & 53.8 & 55.0 (4.1c) \\
\textbf{FlashRUA (Ours, 1-Attempt)} & Kimi-K3.1 & None & \checkmark & $\times$ & $\times$ & $\times$ & $\times$ & 220--520 st. & \textbf{65.0} & -- \\
\textbf{FlashRUA (Ours, 3-Attempt)} & Kimi-K3.1 & None & \checkmark & $\times$ & $\times$ & $\times$ & \checkmark & $\le$1800\,s (sim-p.) & \textbf{80.0}\textsuperscript{c} & -- \\
\midrule
\multicolumn{11}{l}{\emph{Group II: Zero-Shot LLM Planner + Frozen LIBERO-Trained VLA ($\pi_{0.5}$)}} \\
RPent (VLA + memory agent)~\cite{zhang2026harnessvla,rart2026} & DS-V4.1 & Frozen VLA & \checkmark & $\times$ & \checkmark & \checkmark\textsuperscript{d} & $\times$ & $\le$1800\,s (1$\times$ RT) & 76.3 & 57.5 \\
RA-RT (async VLA + notes)~\cite{rart2026} & DS-V4.1 & Frozen VLA & \checkmark & $\times$ & \checkmark & \checkmark & \checkmark & $\le$1800\,s (1$\times$ RT) & 80.0 & -- \\
\textbf{FlashRUA + \texttt{pi05\_libero} (Ours)} & DS-V4.1 & Frozen VLA & \checkmark & $\times$ & \checkmark & $\times$ & $\times$ & 220--520 st. & 46.2\textsuperscript{$\dagger$} & \textbf{70.0} (2.9c) \\
\midrule
\multicolumn{11}{l}{\emph{Group III: LIBERO-Trained End-to-End VLAs \& Post-Trained RUA Planners}} \\
\texttt{pi05\_libero} (standalone 40-task VLA)~\cite{black2024pi0} & None & LIBERO VLA & $\times$ & $\times$ & \checkmark & $\times$ & $\times$ & 220--520 st. & 26.2 ($-68.8$\,pp) & \textbf{95.0} \\
AgenticRoboRL (9B RL + VLA)~\cite{rart2026} & Qwen3.5-9B & LIBERO SFT+RL & \checkmark & $\times$ & \checkmark & \checkmark & $\times$ & $\le$1800\,s (1$\times$ RT) & 51.3 & 55.0 \\
RA-RT (9B distilled + VLA)~\cite{rart2026} & Qwen3.5-9B & LIBERO SFT+RL & \checkmark & $\times$ & \checkmark & \checkmark & \checkmark & $\le$1800\,s (1$\times$ RT) & 72.5 & -- \\
\midrule
\multicolumn{11}{l}{\emph{Group IV: Unconstrained-Step / Modified-Controller Context (10,000 steps, 6\,h limit, no 220--520 cap; 80 tasks $\times$ 10 states = 800 eps)}} \\
ORA (cuRobo + \texttt{JOINT\_POS} code)~\cite{ora2026v01} & DS-V4.1 & None & \checkmark & \checkmark & $\times$ & $\times$ & $\times$ & 10k st. / 6\,h\textsuperscript{e} & 87.5 (700/800) & -- \\
RPent (ORA 800-case protocol)~\cite{zhang2026harnessvla,ora2026v01} & DS-V4.1 & Frozen VLA & \checkmark & $\times$ & \checkmark & \checkmark\textsuperscript{d} & $\times$ & 10k st. / 6\,h & 92.2 (738/800) & -- \\
\bottomrule
\end{tabular}}
\vspace{3pt}
\par\noindent\begin{minipage}{\linewidth}\footnotesize
Note: Protocols differ across groups (strict 220--520 steps vs.\ 1$\times$ RT $\le$1800\,s vs.\ unconstrained 10k-step context); direct controlled ablations appear in Table~\ref{tab:libero_controlled}.
\textsuperscript{*}Same-machine Fast-RUA (retains simulator robot mask; Kimi-K3.1 also scores 37.5\%); Standard LIBERO parentheses show winning calls/ep.
\textsuperscript{a}Also uses Molmo + Witness VLM.
\textsuperscript{b}60-task non-Long subset (final / ever-achieved SR; FlashRUA scores 58.3--83.3\% on same 60 tasks).
\textsuperscript{c}Conservative lower bound (3 non-winning attempt-3 API errors); sim-paused clock differs from 1$\times$ RT.
\textsuperscript{d}Uses cross-episode memory, 1024\,px RGB, and live \texttt{terminated} feedback.
\textsuperscript{$\dagger$}Blind Turn-1 \texttt{vla\_skill(140..200)} exhausts 220--300 step caps (Section~\ref{sec:res_pro}).
\textsuperscript{e}Hot-swaps RoboSuite \texttt{OSC\_POSE} to \texttt{JOINT\_POSITION} + cuRobo V2 with no 220--520 step cap (verified in ORA source code).
\end{minipage}
\end{table}

\begin{table}[htbp]
\centering
\caption{\textbf{Internal FlashRUA controlled ablation on LIBERO-PRO (all 80 tasks, \texttt{state=2}, strict 220/280/300/520 7D \texttt{OSC\_POSE} steps, 0 restarts, 0 memory, 0 errors across all 560 episodes).} Every row shares identical hardware, RGB-D observations, and byte-identical core system prompt (plus additive plugin interface lines); checkmarks (\checkmark/$\times$) toggle external plugins (\textbf{SAM3}, \textbf{GraspNet}). Suite columns average 20 tasks each; \textbf{Overall SR} includes exact 95\% Wilson confidence intervals.}
\label{tab:libero_controlled}
\resizebox{\linewidth}{!}{%
\begin{tabular}{lcc|cccc|cc}
\toprule
FlashRUA Configuration & SAM3 & Grasp & Spatial & Object & Goal & Long10 & Overall SR [95\% CI] (\%) & Calls (All / Win) \\
\midrule
\multicolumn{9}{l}{\emph{Planner: \texttt{DeepSeek-V4.1-Flash} (\texttt{deepseek-v41-flash-1017})}} \\
No SAM3 (RGB-D only) & $\times$ & $\times$ & 20.0 & 40.0 & 35.0 & 20.0 & 28.8 [20.0, 39.5] & 15.7 / 5.7 \\
Open-Loop (no Spotter) & \checkmark & $\times$ & 65.0 & \textbf{65.0} & 40.0 & \textbf{40.0} & 52.5 [41.7, 63.1] & 10.2 / \textbf{3.3} \\
Base (+ SAM3 + Spotter) & \checkmark & $\times$ & 60.0 & \textbf{65.0} & \textbf{50.0} & \textbf{40.0} & 53.8 [42.9, 64.3] & \textbf{9.9} / 3.6 \\
+ GraspNet & \checkmark & \checkmark & \textbf{80.0} & 60.0 & \textbf{50.0} & \textbf{40.0} & \textbf{57.5} [46.6, 67.7] & 10.7 / 4.3 \\
\midrule
\multicolumn{9}{l}{\emph{Planner: \texttt{Kimi-K3.1} (\texttt{kimi-k3-1})}} \\
No SAM3 (RGB-D only) & $\times$ & $\times$ & 80.0 & 55.0 & 55.0 & 40.0 & 57.5 [46.6, 67.7] & 9.0 / \textbf{3.5} \\
Base (+ SAM3 + Spotter) & \checkmark & $\times$ & 80.0 & \textbf{80.0} & 45.0 & \textbf{55.0} & \textbf{65.0} [54.1, 74.5] & \textbf{8.0} / 3.8 \\
+ GraspNet & \checkmark & \checkmark & \textbf{85.0} & 65.0 & \textbf{60.0} & 40.0 & 62.5 [51.5, 72.3] & 8.9 / 4.1 \\
\bottomrule
\end{tabular}}
\end{table}
\FloatBarrier

\subsection{RQ2 (Part I): \emph{Slow-Early, Fast-Late} Mechanism and Pure-RGB Transfer}
\label{sec:res_hanoi}
\begin{figure}[t]
\centering
\includegraphics[width=\linewidth]{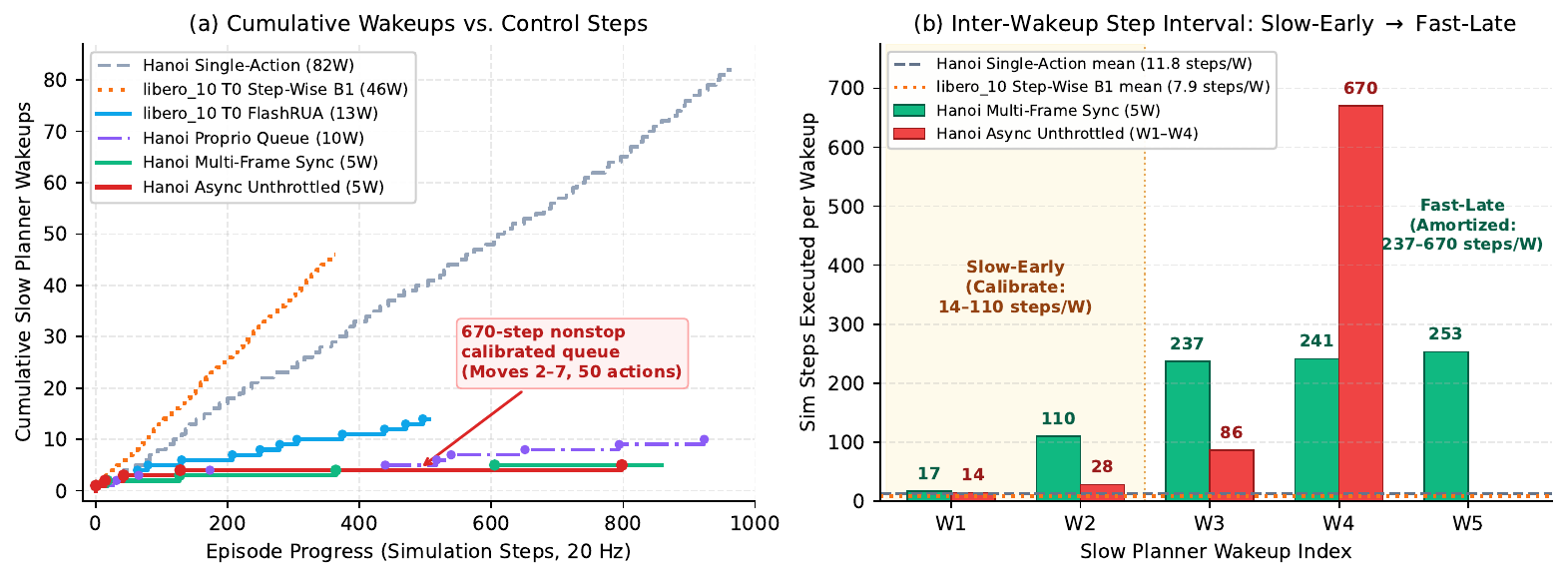}
\caption{\textbf{Empirical \emph{Slow-Early, Fast-Late} wakeup dynamics.} (a)~Cumulative Slow Planner wakeups vs.\ 20\,Hz control steps across simulated Hanoi and \texttt{libero\_10} T0. (b)~Simulation steps executed per wakeup on Hanoi, expanding from 14--110 steps during early calibration to 237--670 steps in late amortized queues.}
\label{fig:slow_early}
\end{figure}

To dissect FlashRUA's \emph{slow-early, fast-late} mechanism from a cold start ($\mathcal{V}_0=\emptyset$) under strictly pure-RGB inputs (zero depth, zero segmentation), Table~\ref{tab:hanoi} evaluates five progressive configurations on physics-based MuJoCo 3-disk Tower of Hanoi (\texttt{Gemini-4-Argon} + local \texttt{RoboBrain2.0-7B} Spotter).
Mechanism ablations (rows 1--4) confirm our causal chain: \emph{Single-Action} solves on the first run (95.1\% tool reuse) but spends 92.2\% of simulator-scheduled wall time waiting on 82 individual wakeups; naive \emph{Open-Loop Queue} bypasses the Spotter (24 checks across 120 actions) and drifts into failure; adding encoder-feedback \texttt{move\_to} and same-cycle reflexes (\emph{Proprio Queue}) restores accurate stacking at 8.2$\times$ fewer wakeups; and adding 4-frame Spotter inputs plus multi-frame Slow keyframes (\emph{Multi-Frame Sync}) compresses wakeups 16.4$\times$ ($82 \to 5$, 5.60$\times$ lower simulator-scheduled time across 92 visual checks, 0 runtime errors).
Separately, \emph{Async Unthrottled} (row 5) illustrates an unthrottled faster-than-real-time simulator bound (only 1 async Spotter query completes before 150--300\,ms fast-sim primitives finish), motivating real-time 20\,Hz pacing tests.
Figure~\ref{fig:slow_early} confirms the temporal shift directly: whereas single-action baselines wake at a flat rate (7.9--11.8 steps/wakeup), \emph{Multi-Frame Sync} expands inter-wakeup intervals 13.9--14.9$\times$ from early calibration (17 steps) to late amortized queues (237--253 steps, 21.5$\times$ lower late-episode wakeup rate).

\paragraph{Supporting Pure-RGB Case Studies: Multi-Stage Transfer ($m>1$) vs.\ Single-Action Stopping ($m=1$) (Appendices~\ref{app:cross}--\ref{app:spatial}).}
Two smaller-scale pure-RGB case studies illustrate boundary behavior without claiming population-level significance:
(1)~in a 5-task multi-stage queue ($m>1$) transfer case study on \texttt{libero\_10} and RoboSuite 1.4.1 (Appendix~Table~\ref{tab:cross}), cold-start FlashRUA solves 4/5 tasks identically to matched 8-step Step-Wise RUA while cutting mean wakeups 2.77$\times$ (3.19$\times$ on long-horizon \texttt{libero\_10}) and simulator-scheduled time 2.13$\times$ with 96.7\% pooled tool reuse (0/53 runtime Spotter errors), exposing sub-centimeter single-view foreshortening on \texttt{ToolHang} as a failure boundary; and
(2)~in a 10-task single-action stopping ($m=1$, no Action Queues) case study across \texttt{libero\_spatial} (Appendix~Tables~\ref{tab:stop_ablation}--\ref{tab:stop_ablation_full}), local \texttt{RoboBrain2.0-7B} isolates visual stopping independently of queue amortization, achieving 60\% (6/10) vs.\ 50\% for both Clock-Only B2 and Cloud Spotter \texttt{gpt-6.2-sol} and 20\% for Step-Wise B1 (0/5 for 60-step open-loop B0), cutting Spotter decision latency 10.6$\times$ ($7.42 \to 0.70$\,s/call) with 100\% pooled 3-tool convergence across unseen tasks.

\begin{table}[t]
\centering
\caption{\textbf{Progressive ablation on physics-based simulated 3-disk Tower of Hanoi in MuJoCo} (Franka Panda, 1000-step horizon, cold-start $\mathcal{V}_0=\emptyset$, local \texttt{RoboBrain2.0-7B} Spotter). \texttt{Wakeups} counts Slow Planner calls ($N_{\text{wake}}$); \texttt{Actions} counts executed micro-actions ($N_{\text{act}}$); \texttt{Sim-Sched.\ Wall} measures elapsed time under our simulator scheduler (Section~\ref{sec:method_preempt}).}
\label{tab:hanoi}
\resizebox{\linewidth}{!}{%
\begin{tabular}{llccccccc}
\toprule
Configuration & Key Mechanism Added & Solved & Wakeups & Actions & Sim Steps & Planner (s) & Exec+Spot (s) & Sim-Sched.\ Wall (s) \\
\midrule
Single-Action & Single-action binary Spotter (cold-start baseline) & \checkmark & 82 & 82 & 964 & 1575.6 & 133.1 & 1708.7 \\
+ Open-Loop Queue & Action queue + batch register (bypassed Spotter) & $\times$ & 28 & 120 & 824 & 674.4 & 68.9 & 743.3 \\
+ Proprio Queue & + \texttt{eef\_pos} \texttt{move\_to} + same-cycle reflexes & \checkmark & 10 & 67 & 925 & 389.0 & 123.5 & 512.5 \\
+ Multi-Frame (Sync) & + 4-frame Spotter + multi-frame Slow keyframes & \checkmark & \textbf{5} & \textbf{57} & 858 & \textbf{186.1} & 118.8 & 304.9 \\
\midrule
+ Async (Unthrottled)\textsuperscript{*} & + async Spotter + early-exit grip + all-in queue & \checkmark & \textbf{5} & 63 & \textbf{799} & 241.8 & \textbf{33.7} & \textbf{275.5} \\
\bottomrule
\end{tabular}}
\vspace{2pt}
\par\noindent\begin{minipage}{\linewidth}\footnotesize
\textsuperscript{*}Unthrottled simulator upper bound (only 1 async Spotter query completes before fast-sim primitives finish; not a real-time speedup claim).
\end{minipage}
\end{table}

\subsection{RQ3 (Part II): Local 7B Teacher-to-RGB SFT and Online PAP-GRPO}
\label{sec:res_rl}
Separately from the training-free frontier harness in Sections~\ref{sec:res_pro}--\ref{sec:res_hanoi}, Table~\ref{tab:hanoi_posttrain} and Figure~\ref{fig:hanoi_rl} evaluate our optional local 7B learning pipeline—base \texttt{RoboBrain2.0-7B}, asymmetric privileged-teacher-to-RGB multi-turn SFT, and 60-step on-policy PAP-GRPO (\texttt{+ RL-60})—across 84 held-out randomized Tower of Hanoi layouts (\texttt{seed=13..96}, greedy decoding, frozen \texttt{RoboBrain2.0-7B} visual Spotter, 0 rollout errors across all 336 episodes):

\begin{figure}[t]
\centering
\includegraphics[width=0.68\linewidth]{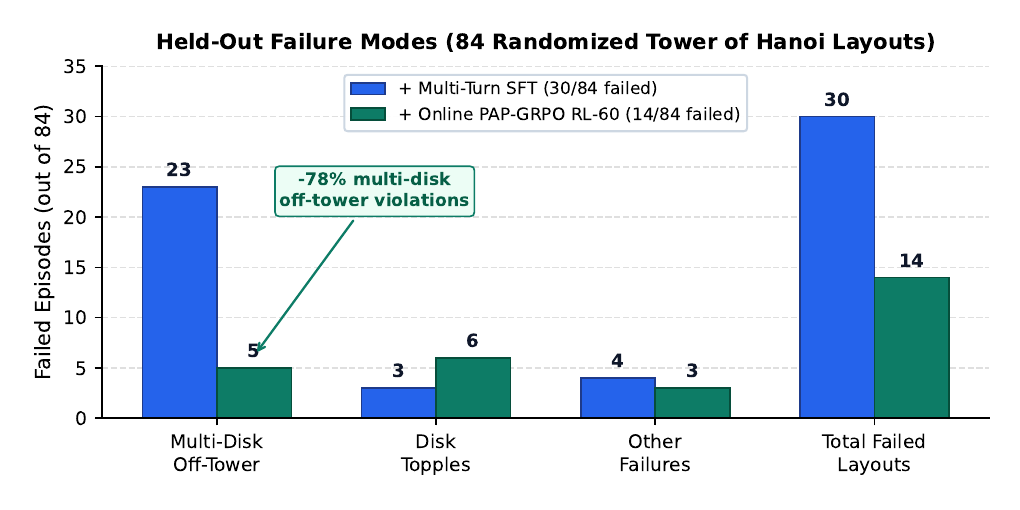}
\caption{\textbf{Held-out failure-mode breakdown across 84 randomized Tower of Hanoi layouts (\texttt{seed=13..96}).} Online PAP-GRPO (\texttt{RL-60}) cuts multi-disk simultaneous off-tower violations by 78\% ($23 \to 5$), reducing total failed layouts from 30 to 14 (overall and single-call success rates appear in Table~\ref{tab:hanoi_posttrain}).}
\label{fig:hanoi_rl}
\end{figure}
\begin{enumerate}
    \item \emph{Zero-shot base 7B failure is structural, not output truncation.}
    Base \texttt{RoboBrain2.0-7B} achieves $0.0\%$ (0/84) strict success at both 4,608-token and 16,384-token per-call caps (64/84 episodes produce zero valid queues at 4,608 tokens; at 16,384 tokens, 261/627 calls truncate and 271/366 non-truncated calls remain schema-invalid while all 95 valid outputs fit within 4,608 tokens).
    \item \emph{Asymmetric teacher-to-RGB multi-turn SFT unlocks amortized pure-RGB queue execution.}
    Fine-tuning on the 5,000-episode perturbed teacher corpus lifts strict zero-violation success from $0.0\%$ to $64.3\%$ (54/84; unadjusted two-sided exact McNemar $p < 10^{-15}$) with zero episodes failing to emit a valid queue, while cutting mean planner calls $3.59\times$ and output tokens $3.96\times$ (Table~\ref{tab:hanoi_posttrain}).
    \item \emph{60 steps of on-policy PAP-GRPO raise strict success by +19.0\,pp via physical legality, not speedup.}
    \texttt{RL-60} raises strict success to \textbf{83.3\%} (70/84; paired $+19.0$\,pp [95\% bootstrap CI: $+6.0, +32.1$], $+24/-8$ vs.\ SFT, unadjusted exact McNemar $p = 0.0070$; single-call gain $19.0\% \to 23.8\%$ is non-significant at $p = 0.5034$), driven by a 78\% drop in multi-disk off-tower violations (Figure~\ref{fig:hanoi_rl}).
    Crucially, even on the 46 shared winning layouts, \texttt{RL-60} averages slightly more calls (2.28 vs.\ 1.91), control steps (912.9 vs.\ 887.6), output tokens (6,914 vs.\ 6,467), and analytical proxy time (287.0\,s vs.\ 263.4\,s) than SFT; thus in this 60-step regime, online PAP-GRPO delivers a strong reliability gain at a modest per-episode cost increase rather than per-episode speedup.
    Longer RL checkpoints at step 100 (65/84, $p=0.359$) and step 120 (68/84, $p=0.815$) yielded no further improvement over \texttt{RL-60}.
\end{enumerate}

\begin{table}[t]
\centering
\caption{\textbf{Post-training and online PAP-GRPO on 84 held-out randomized Tower of Hanoi layouts (\texttt{seed=13..96}).}
All policies deploy strictly from pure RGB + encoder inputs (greedy decoding, frozen \texttt{RoboBrain2.0-7B} visual Spotter, same-cycle reflexes, $\le 8$ calls, 1,400 steps; \texttt{4,608}/\texttt{16,384} denote per-call token caps). \texttt{Success} reports exact 95\% Wilson CIs; efficiency columns are all-episode means.}
\label{tab:hanoi_posttrain}
\resizebox{\linewidth}{!}{%
\begin{tabular}{lcccccc}
\toprule
Method & Strict Success [95\% CI] (\%) $\uparrow$ & Single-Call (\%) $\uparrow$ & Avg.\ Calls & Executed Actions & Output Tokens & Time (s) \\
\midrule
\texttt{RoboBrain2.0-7B} (4,608) & 0.0 [0.0, 4.4] & 0.0 & 7.06 & 3.61 & 26,253 & 627.1 \\
\texttt{RoboBrain2.0-7B} (16,384) & 0.0 [0.0, 4.4] & 0.0 & 7.46 & 7.32 & 66,301 & 2,139.6 \\
+ Multi-Turn SFT (5K) & 64.3 [53.6, 73.7] & 19.0 & \textbf{1.96} & 45.01 & \textbf{6,631} & \textbf{332.1} \\
+ Online PAP-GRPO (\texttt{RL-60}) & \textbf{83.3} [73.9, 89.8] & \textbf{23.8} & 2.12 & 55.40 & 6,976 & 368.0 \\
\bottomrule
\end{tabular}}
\end{table}

\section{Limitations and Conclusion}
\label{sec:limitations}

\paragraph{Limitations and Future Work.}
Four concrete boundaries frame our results.
First, our simulator harness pauses at checkpoints (\texttt{sync\_poll} and sim-paused inference in LIBERO-PRO) to align with MuJoCo's accelerated physics clock (and unthrottled async polling outpaces 600\,ms VLM inference); consequently, our 3-attempt $\le$1800\,s curves and Hanoi elapsed times are not directly convertible into 1$\times$ real-time speedups against asynchronous systems such as RA-RT, and physical 20--50\,Hz robot validation is needed to measure real-world reactive braking latency.
Moreover, while our Spotter abstains rarely (\texttt{UNKNOWN} on 2.5\% of 769 LIBERO-PRO checks) and has 0 runtime parse errors, defaulting uncertain checks to \texttt{PASS} is permissive toward false negatives, and evaluating planner-supplied \texttt{intent\_brief}/\texttt{spotter\_guidance} is not fully planner-blinded; manually annotated visual precision/recall and a planner-blinded Spotter ablation remain important future work.
Second, our LIBERO-PRO benchmark evaluates one held-out initial state per task (\texttt{state=2}, 80 tasks) under unmodified 7D \texttt{OSC\_POSE} control, leaving multi-state sweeps and collision-free joint-space planning to future work; similarly, our Standard LIBERO VLA lift ($55.0\% \to 70.0\%$, $p=0.180$ vs.\ base; $p=0.096$ vs.\ Fast-RUA) is an observed gain on 40 tasks rather than statistically significant at $\alpha=0.05$.
Third, Part~II (7B SFT+RL) uses asymmetric privileged-teacher-to-RGB distillation during Stage-1 data collection and simulator-state legality/progress rewards during Stage-3 RL on a single benchmark family and a single training seed (deployment remains strictly RGB + encoder only); Stage-1 nonterminal stops are dominated by proprioceptive slip recovery (6,982 vs.\ 14 visual aborts), malformed-span fallback frequency was not logged separately during the 60-step run, individual RL components (privileged thought supervision, fault-span credit vs.\ turn-level credit, terminal-only vs.\ progress-shaped reward, group filtering) are not yet ablated separately, and \texttt{RL-60} trades a modest call/step increase for higher reliability.
Fourth, AST parameter lifting currently canonicalizes translational literals and stationary holds rather than general quaternion-target loops (with \texttt{ToolHang} foreshortening remaining challenging), and our single-action \texttt{libero\_spatial} study evaluates one seed across 10 tasks (6/10 vs.\ 5/10 for B2).

\paragraph{Conclusion.}
Framing Robot-Use Agents around a unified \emph{slow-early, fast-late} executor protocol cleanly decouples training-free frontier execution from optional local-model learning.
In \textbf{Part~I (Training-Free Harness)}, pairing blindfolded Action Queues with same-cycle proprioceptive reflexes, lightweight visual Spotters, and modular perception or VLA plugins yields strong strict-step performance on LIBERO-PRO (57.5\% with zero external vision weights on RGB-D; 65.0\% single-attempt with shared SAM3 in 3.6--3.8 calls/win; 80.0\% eventual success across up to 3 sim-paused attempts without VLA or notes) and 70.0\% on Standard LIBERO in 2.9 calls/win with frozen $\pi_{0.5}$, while compressing cold-start pure-RGB wakeups $82 \to 5$ on simulated Tower of Hanoi.
In \textbf{Part~II (Local 7B Queue Learning)}, the exact same JSON queue executor supports asymmetric teacher-to-RGB multi-turn SFT ($0.0\% \to 64.3\%$) and 60-step on-policy PAP-GRPO ($83.3\%$, $p=0.0070$) across 84 unseen randomized layouts.
Together, FlashRUA establishes a practical, modular executor protocol for amortized long-horizon Robot-Use Agents across both frontier zero-shot and distilled local-model regimes.

\bibliographystyle{\BibStyle}
\bibliography{references}

@inproceedings{bacon2017optioncritic,
  title={The Option-Critic Architecture},
  author={Bacon, Pierre-Luc and Harb, Jean and Precup, Doina},
  booktitle={Proceedings of the AAAI Conference on Artificial Intelligence},
  year={2017}
}

@inproceedings{liang2023cap,
  title={Code as Policies: Language Model Programs for Embodied Control},
  author={Liang, Jacky and Huang, Wenlong and Xia, Fei and Xu, Peng and Hausman, Karol and Ichter, Brian and Florence, Pete and Zeng, Andy},
  booktitle={IEEE International Conference on Robotics and Automation (ICRA)},
  year={2023}
}

@article{wang2023voyager,
  title={Voyager: An Open-Ended Embodied Agent with Large Language Models},
  author={Wang, Guanzhi and Xie, Yuqi and Jiang, Yunfan and Mandlekar, Ajay and Xiao, Chaowei and Zhu, Yuke and Fan, Linxi and Anandkumar, Anima},
  journal={arXiv preprint arXiv:2305.16291},
  year={2023}
}

@inproceedings{zhang2023boss,
  title={Bootstrap Your Own Skills: Learning to Solve New Tasks with Large Language Model Guidance},
  author={Zhang, Jesse and Zhang, Jiahui and Pertsch, Karl and Liu, Ziyi and Ren, Xiang and Chang, Minsuk and Sun, Shao-Hua and Lim, Joseph J.},
  booktitle={Conference on Robot Learning (CoRL)},
  year={2023}
}

@inproceedings{kim2024openvla,
  title={OpenVLA: An Open-Source Vision-Language-Action Model},
  author={Kim, Moo Jin and Pertsch, Karl and Karamcheti, Siddharth and Xiao, Ted and Balakrishna, Ashwin and Nair, Suraj and Rafailov, Rafael and Foster, Ethan and Lam, Grace and Sanketi, Pannag and others},
  booktitle={Conference on Robot Learning (CoRL)},
  year={2024}
}

@inproceedings{black2024pi0,
  title={$\pi_0$: A Vision-Language-Action Flow Model for General Robot Control},
  author={Black, Kevin and Brown, Noah and Driess, Danny and Esmail, Adnan and Equi, Michael and Finn, Chelsea and Fusai, Niccolo and Groom, Lachy and Hausman, Karol and Ichter, Brian and others},
  booktitle={Robotics: Science and Systems (RSS)},
  year={2025}
}

@article{nvidia2025gr00t,
  title={GR00T N1: An Open Foundation Model for Generalist Humanoid Robots},
  author={{NVIDIA}},
  journal={arXiv preprint arXiv:2503.14734},
  year={2025}
}

@article{lrll2024,
  title={Lifelong Robot Library Learning: Bootstrapping Composable and Generalizable Skills for Embodied Control with Language Models},
  author={Wang, Z. and others},
  journal={arXiv preprint arXiv:2406.18746},
  year={2024}
}

@article{asd2024,
  title={Agentic Skill Discovery},
  author={Chen, Y. and others},
  journal={arXiv preprint arXiv:2405.15019},
  year={2024}
}

@inproceedings{cam2025,
  title={Code-as-Monitor: Constraint-aware Visual Programming for Reactive and Proactive Robotic Failure Detection},
  author={Guo, Enshen and others},
  booktitle={IEEE/CVF Conference on Computer Vision and Pattern Recognition (CVPR)},
  year={2025}
}

@inproceedings{rtc2025,
  title={Real-Time Execution of Action Chunking Flow Policies},
  author={Black, Kevin and others},
  booktitle={Advances in Neural Information Processing Systems (NeurIPS)},
  year={2025}
}

@inproceedings{fiper2025,
  title={Failure Prediction at Runtime for Generative Robot Policies},
  author={Xu, C. and others},
  booktitle={Advances in Neural Information Processing Systems (NeurIPS)},
  year={2025}
}

@inproceedings{capx2026,
  title={CaP-X: A Framework for Benchmarking and Improving Coding Agents for Robot Manipulation},
  author={CaP-X Team},
  booktitle={International Conference on Machine Learning (ICML)},
  year={2026},
  note={arXiv:2603.22435}
}

@inproceedings{agentchord2026,
  title={From Reaction to Anticipation: Proactive Failure Recovery through Agentic Task Graph for Robotic Manipulation},
  author={Xu, Y. and others},
  booktitle={Robotics: Science and Systems (RSS)},
  year={2026},
  note={arXiv:2605.11951}
}

@article{aspire2026,
  title={ASPIRE: Agentic /Skills Discovery for Robotics},
  author={ASPIRE Team},
  journal={arXiv preprint arXiv:2607.00272},
  year={2026}
}

@article{vlacorrector2026,
  title={VLA-Corrector: Lightweight Detect-and-Correct Inference for Adaptive Action Horizon},
  author={Pan, Yi and others},
  journal={arXiv preprint arXiv:2607.01804},
  year={2026}
}

@article{hero2026,
  title={Practice Makes Policies: Bootstrapping and Consolidating Robotic Capabilities from Zero Human Demonstrations},
  author={Li, Jialiang and others},
  journal={arXiv preprint arXiv:2607.26809},
  year={2026}
}

@article{harecap2026,
  title={HaReCAP: Habitual-action Grounding for Recursive Large Language Model Agents},
  author={HaReCAP Team},
  journal={arXiv preprint arXiv:2608.16447},
  year={2026}
}

@article{zetta2026,
  title={Zetta $\zeta$: An Efficient Closed-Loop Embodied Harness for Self-Evolving Physical Intelligence},
  author={Ding, Xin and others},
  journal={arXiv preprint arXiv:2608.16590},
  year={2026}
}

@article{react2026,
  title={React When You Need To: Event-Triggered Asynchronous Inference for VLA Policies},
  author={React Team},
  journal={arXiv preprint arXiv:2609.22587},
  year={2026}
}

@article{racap2026,
  title={RACaP: Agentic Reasoning, Acting, and Coding as Policies for Evolvable Robot Learning},
  author={Li, Zexi and others},
  journal={arXiv preprint arXiv:2609.29394},
  year={2026}
}

@article{hexaanything2026,
  title={Self-Evolving Coding Agents: From Digital Programs to Physical-World Intelligence},
  author={HexaFuture Team},
  journal={arXiv preprint arXiv:2609.35432},
  year={2026}
}

@article{proactvlm2026,
  title={ProAct-VLM: Pre-Failure Vision-Language Task Replanning with Continuous Perception Feedback},
  author={ProAct-VLM Team},
  journal={arXiv preprint arXiv:2609.37681},
  year={2026}
}

@article{motormind2026,
  title={MotorMind: Scaffolding General Vision Language Models for Zero-Shot Robot Manipulation},
  author={MotorMind Team},
  journal={arXiv preprint arXiv:2609.38078},
  year={2026}
}

@article{roboharness2026,
  title={RoboHarness: Minimal Coding Harness, General Robot Agents},
  author={Qu, Bince and others},
  journal={arXiv preprint arXiv:2610.14018},
  year={2026}
}

@article{pica2026,
  title={PICA: Make $\pi_{0.5}$ Learn to Call Astra for Reliable and Efficient Robot Manipulation},
  author={Sun, Jianli and others},
  journal={arXiv preprint arXiv:2610.14117},
  year={2026}
}

@article{captain2026,
  title={CaPtain: Post-Training Open Robot-Use Agents with a Physics Critic},
  author={CaPtain Team},
  journal={arXiv preprint arXiv:2610.40799},
  year={2026}
}

@article{acecap2026,
  title={ACE-CaP-0: Real-World Code-as-Policies in the Era of Experience},
  author={ACE-CaP Team},
  journal={arXiv preprint arXiv:2611.16872},
  year={2026}
}

@article{robouniverse2026,
  title={RoboUniverse-10K: Toward the Scaling Era of Agentic Robotics via Real-to-Sim Environments},
  author={RoboUniverse Team},
  journal={arXiv preprint arXiv:2611.31002},
  year={2026}
}

@article{roboharnessrl2026,
  title={RoboHarness-RL: Agentic Reinforcement Learning for VLM-Based Robot Manipulation},
  author={RoboHarness-RL Team},
  journal={arXiv preprint arXiv:2611.32016},
  year={2026}
}

@article{xharness2026,
  title={Toward Agentic Robotics: A Large-Scale Study of Harness Design for Robot-Use Agents},
  author={Google Research},
  journal={arXiv preprint arXiv:2611.34778},
  year={2026}
}

@article{egooddball2026,
  title={EgoOddball: Watching or Waiting? Auditing Early Warning in Robot Failure Detection},
  author={EgoOddball Team},
  journal={arXiv preprint arXiv:2611.38981},
  year={2026}
}

@article{pcp2026,
  title={Pixel Code Policy: Discovering Simple Visuomotor Programs from Demonstrations},
  author={Pixel Code Policy Team},
  journal={arXiv preprint arXiv:2611.40331},
  year={2026}
}

@article{resoar2026,
  title={ReSOAR: Towards Responsive and Self-organizing Agentic Robot Systems},
  author={Stiefel, Jan and Alleaume, Arthur and Allen, Jonathan and Wu, Qi and Tidd, Brendan and Liu, Jiajun},
  journal={arXiv preprint arXiv:2612.02952},
  year={2026}
}

@article{rart2026,
  title={RA-RT: Robot Agents in Real Time via Learned Asynchronous Skill Scheduling},
  author={Zhang, Chi and Meng, Shumin and Xie, Yingge and Long, Xiao and Chen, Zhaoxi and Zhang, Wanpeng and Zheng, Sipeng and Lu, Zongqing},
  journal={arXiv preprint arXiv:2611.40946},
  year={2026}
}

@article{arc2026,
  title={Asynchronous Reasoning and Control for Efficient Robot Manipulation},
  author={Dey, Sombit and Van Gool, Luc and Paudel, Danda Pani},
  journal={arXiv preprint arXiv:2611.05155},
  year={2026}
}

@article{skillcomposer2026,
  title={SkillComposer: Learning Reusable Skills for Natural-Language Robot Programming},
  author={Woods, John and Seifi, Hasti},
  journal={arXiv preprint arXiv:2608.14944},
  year={2026}
}

@misc{flashrobo2026,
  title     = {{FlashRobo}: Your {VLM} is a Robot Policy via Real-Time Reasoning},
  author    = {Yang, Xiyuan and Chen, Lingjie and Liu, Pinxin and Yang, Shentao and Wei, Tianxin and others},
  year      = {2026},
  howpublished = {Technical Report},
  url       = {https://xiyuanyang45.github.io/FlashRobo/paper/FlashRobo.pdf}
}

@article{insync2026,
  title   = {{InSync}: Aligning System 1 and System 2 in Agentic Robotics via Reinforcement Learning},
  author  = {Yu, Junwei and Wu, Tsung-Han and Wang, Zirui and Zhao, Fangzhou and Li, Guanyou and others},
  journal = {arXiv preprint arXiv:2612.04415},
  year    = {2026}
}

@article{chunkact2026,
  title   = {{ChunkAct}: Action Chunking for Agentic Robotics},
  author  = {Xu, Bingxin and Bao, Wenrui and Liu, Xinxin and Zhou, Jiawei and Shang, Yuzhang and others},
  journal = {arXiv preprint arXiv:2610.18874},
  year    = {2026}
}

@article{caap2026,
  title   = {{CaAP}: Code as Adaptive Policies for Cold-Start Robot Manipulation},
  author  = {Huang, Pianran and Liu, Ziyi and Luo, Zhaoxin and Tan, Qichen and Xu, Jiajie and others},
  journal = {arXiv preprint arXiv:2611.40563},
  year    = {2026}
}

@article{fastrua2026,
  title   = {{Fast-RUA}: Post-Training a Real-Time Robot-Use Agent},
  author  = {Guo, Yanjiang and Yan, Haodong and Zhong, Zhide and Ban, Tun and Gao, Jingyue and others},
  journal = {arXiv preprint arXiv:2612.06021},
  year    = {2026}
}

@article{phycoder2026,
  title   = {{Phycoder}: Physical Coding Model via Efficient Reinforcement Learning for Generalizable and Native Robot-Use},
  author  = {Liu, Xvyuan and Zhang, Honglin and Zheng, Zhiheng and Wang, Zhaolu and Li, Zhuohang and others},
  journal = {arXiv preprint arXiv:2612.15470},
  year    = {2026}
}

@article{stageguard2026,
  title   = {{StageGuard}: Learning Stage Transitions for Long-Horizon Robot Tasks via Agentic Distillation},
  author  = {Huang, Jinbang and Hu, Yuanzhao and Li, Zhiyuan and Qi, Ran and Xiao, Yixin and others},
  journal = {arXiv preprint arXiv:2609.20791},
  year    = {2026}
}

@article{esc2026,
  title   = {Credit Where Credit Is Due: Milestone-Guided Reinforcement Learning for Vision-Language-Action Models},
  author  = {Xu, Changhua and Yu, En and Xuan, Junyu and Zhang, Guangquan and Lu, Jie},
  journal = {arXiv preprint arXiv:2612.09598},
  year    = {2026}
}

@inproceedings{onetwovla2026,
  title     = {{OneTwoVLA}: A Unified Vision-Language-Action Model with Adaptive Reasoning},
  author    = {Lin, Fanqi and Nai, Ruiqian and Hu, Yingdong and You, Jiacheng and Zhao, Junming and others},
  booktitle = {International Conference on Learning Representations (ICLR)},
  year      = {2026}
}

@inproceedings{fastinslow2025,
  title     = {{Fast-in-Slow}: A Dual-System {VLA} Model Unifying Fast Manipulation within Slow Reasoning},
  author    = {Chen, Hao and Liu, Jiaming and Gu, Chenyang and Liu, Zhuoyang and Zhang, Renrui and others},
  booktitle = {Advances in Neural Information Processing Systems (NeurIPS)},
  year      = {2025}
}

@inproceedings{thinkact2025,
  title     = {{ThinkAct}: Vision-Language-Action Reasoning via Reinforced Visual Latent Planning},
  author    = {Huang, Chi-Pin and Wu, Yueh-Hua and Chen, Min-Hung and Wang, Yu-Chiang Frank and Yang, Fu-En},
  booktitle = {Advances in Neural Information Processing Systems (NeurIPS)},
  year      = {2025}
}

@misc{ora2026v01,
  title        = {{ORA} v0.1: Robot-Use Agents Now Write Code, Move Smoothly, and Reach 40\% on {RoboDojo}},
  author       = {Yang, Yuanbo and Chen, Junda and Peng, Quanquan and Wu, Yulun and Duan, Shaoxiong and Zhang, Hao},
  year         = {2026},
  month        = nov,
  howpublished = {FastRUA Blog},
  url          = {https://fastrua.ai/blog/2026-11-code-mode/}
}

@article{zhang2026harnessvla,
  title   = {Harness {VLA}: Steering Frozen {VLAs} into Reliable Manipulation Primitives via Memory-Guided Agents},
  author  = {Zhang, Yixian and Zhang, Huanming and Gao, Feng and Li, Xiao and Liu, Zhihao and Zhu, Chunyang and Qiu, Jiaxing and Yan, Yuchen and Liu, Jiyuan and Tang, Wenhao and Fang, Zhengru and Nie, Yi and Wei, Changxu and Wang, Yu and Ding, Wenbo and Yu, Chao},
  journal = {arXiv preprint arXiv:2607.08448},
  year    = {2026}
}

\clearpage
\appendix
\section{Supplementary Implementation, Plugin Geometry, and Reproducibility Details}
\label{app:impl}

\paragraph{AST Library Governance, Cloud Hedging, and Simulator vs.\ Real-Robot Clock.}
In the AST Action Library ($\mathcal{V}_w$), lifted primitives promote after $f_{\min}$ clean runs ($f_{\min}=2$ for cold-start discovery; $f_{\min}=1$ for batch-registered queue primitives), stay bounded at $V_{\max}=16$ via frequency-weighted LRU pruning ($<500$-token prefix), and auto-demote if error rate exceeds 50\% over $\ge 4$ calls.
In the $m=1$ cloud Spotter ablation, \emph{Hedged First-to-Respond} dispatches $K=2$ parallel \texttt{gpt-6.2-sol} workers (constrained 1-word \texttt{GO}/\texttt{STOP}) and cancels the slower sibling, cutting tail latency from $\max(L_1, L_2)$ to $\min(L_1, L_2)$.
Because MuJoCo advances physics faster than real time, our simulator uses deterministic checkpoint pausing (\texttt{sync\_poll}, $T_{\text{exec},k} = T_{\text{sim},k} + T_{\text{spot\_wait},k}$) solely as an evaluation alignment device; on a real 20--50\,Hz robot gliding asynchronously under $K$ staggered workers ($f_{\text{eff}}=K/L$), safe braking obeys
\begin{equation}
    T_{\text{visible\_lead}} > T_{\text{capture}} + T_{\text{infer}} + T_{\text{dispatch}} + T_{\text{brake}},
    \label{eq:braking}
\end{equation}
where $T_{\text{visible\_lead}}$ is the visual lead time before physical overshoot.

\paragraph{RGB-D Plugin Geometry and VLA Primitive Details.}
(i)~\emph{No SAM3 (\texttt{probe\_depth}):} back-projects planner-selected pixels on the $512\times 512$ calibrated RGB-D image (rendered with pixel ticks and a $+X/+Y/+Z$ world triad) directly to 3D world coordinates using zero external vision weights.
(ii)~\emph{Hollow-container SAM3 centroiding:} under oblique single-view RGB-D, dense front-wall points bias naive point-cloud means by $70.1\,\text{mm}$ on baskets; computing XY centroids via the outlier-filtered core midpoint $\text{mid}(p_5, p_{95}) = \frac{1}{2}(p_5 + p_{95})$ with depth median $Z$ cuts basket centroid error to $7.7\,\text{mm}$ on our calibration check.
(iii)~\emph{Contact-GraspNet frame alignment:} Contact-GraspNet outputs grasp frames with jaw-closing axis along local $+X$, whereas the Franka Panda gripper closes along local $+Y$; we apply $R_{\text{hand}} = R_{\text{grasp}} R_z(-90^\circ)$ before invoking \texttt{move\_to\_frame}.
(iv)~\emph{Preemptible VLA primitives:} \texttt{vla\_pick} runs chunked 7D \texttt{OSC\_POSE} \texttt{pi05\_libero} actions guarded by a same-cycle $2.5\,\text{cm}$ lift \texttt{NEXT} trigger and a 6-step empty-grasp abort, while \texttt{vla\_skill} executes closed-loop contact skills inside the same queue.

\paragraph{Spotter Backend Serialization, Polling Schedules, and Reflex Thresholds.}
Across VLM backends, raw Spotter outputs map onto the unified \texttt{PASS}/\texttt{ABORT} verifier interface: RGB-D milestone checks (\texttt{glm-5-3-flash} low, ${\sim}1.5$ calls/ep at \texttt{post\_grasp\_lift}/\texttt{post\_release}) serialize constrained JSON in $\{\texttt{PASS}, \texttt{FAIL}, \texttt{UNKNOWN}\}$ (\texttt{FAIL} $\to$ \texttt{ABORT}; \texttt{UNKNOWN} $\to$ conservative \texttt{PASS}); pure-RGB 4-frame monitoring (\texttt{RoboBrain2.0-7B}, evaluating $(I_{\text{start}}, I_{\text{prev}}, I_t^{\text{agent}}, I_t^{\text{wrist}})$ with $\Delta p_t$ and $\mathcal{G}_w$) serializes 1-token $\{\texttt{GO}, \texttt{NEXT}, \texttt{ABORT}\}$ (and $\{\texttt{GO}, \texttt{STOP}\}$ for $m=1$ single-action ablations).
At 20\,Hz with calibrated \texttt{vel\_clip=0.9} (${\sim}1.0$\,cm/step), continuous visual polling checks \texttt{coarse} glides at steps 18 and 30 ($H_{\max}=42$) and \texttt{fine} alignment every $\Delta s = 6$ steps up to 18 steps (26--45 steps in multi-stage queues).
Same-cycle proprioceptive guards use fixed thresholds across all tasks: \texttt{set\_gripper()} exits early once finger width stabilizes (6--9 steps on held objects vs.\ 16--20 on empty closes); \texttt{empty\_grasp} fires below $3.0\,\text{mm}$ (distinguishing shut Panda fingers $\le 2.5\,\text{mm}$ from $3.8\text{--}5.5\,\text{mm}$ rims); \texttt{proprio\_slip} triggers below $2.6\,\text{mm}$ with 3-step debounce; and \texttt{proprio\_stall} fires when sustained commands ($\|v\|_1 > 0.25$) over 10 steps yield displacement $<5\,\text{mm}$ and quaternion rotation $<0.05\,\text{rad}$ (20-step $<8\,\text{mm}$ backstop).

\paragraph{Single-Action Binary-Stop Baselines (\texttt{libero\_spatial}).}
Across all 10 \texttt{libero\_spatial} tasks (\texttt{T0}--\texttt{T9}, \texttt{gpt-6.2-astra} medium via Codex, 400 steps, \texttt{vel\_clip=0.9}, $\le 5$-task wave concurrency):
\emph{B0 Long-Horizon CaP} (60-step open-loop scripts, \texttt{gen} only, unmatched 5-task reference \texttt{T0}--\texttt{T4}, 300 steps, \texttt{vel\_clip=0.6});
\emph{B1 Step-Wise RUA} (8-step fixed horizon, \texttt{gen} only, stateless, 0 promoted tools);
\emph{B2 Clock-Only RUA} (12-step fixed clock, persistent thread, retained $\mathcal{V}^*$, no visual Spotter; EgoOddball~\cite{egooddball2026} duration-confound control);
\emph{Cloud Spotter} ($K=2$ hedged \texttt{gpt-6.2-sol}, $7.42$\,s/call); and
\emph{Local Spotter} (single-GPU \texttt{RoboBrain2.0-7B}, $0.70$\,s/call).

\paragraph{Local 7B Post-Training Corpus, Optimization, and Evaluation Specifications.}
The randomized Tower of Hanoi suite randomizes all six ordered $(\text{start\_peg}, \text{goal\_peg})$ pairs, per-disk widths, episode-shared disk thickness (2.0--3.6\,cm), pad colors/positions, and \texttt{table\_z}, verified by strict MuJoCo contact checks (disk-on-pad/disk stacking, $R_{22}\ge 0.95$, $\ge 5$\,cm gripper clearance held for 5 settling steps, zero multi-disk lifts, zero larger-on-smaller or off-peg placements).
Stage-1 teacher collection yields 5,000 distinct seeds and 11,997 planner calls across 8 shards (2,500 perturbed episodes, 4,300 multi-call episodes; of 6,997 nonterminal stops, 6,982 are \texttt{proprio\_slip}, 14 \texttt{spotter\_abort}, and 1 normal queue exhaustion).
Stage-2 SFT trains with fused AdamW for 3 epochs across 8 GPUs (LoRA $r=32, \alpha=64$, dropout $0.05$ on ViT \texttt{qkv}/\texttt{proj} and LLM attention/FFN projections plus full \texttt{visual.merger}; 4,992 episodes/epoch, global batch size 32, 468 updates, 5\% linear warmup, cosine lr $1.5\times 10^{-4}\!\to\!7.5\times 10^{-6}$, 16,384-token context).
Stage-3 PAP-GRPO runs on 7+1 GPUs (7 SGLang rollout workers with LoRA hot-reloading, $T=0.75$, top-$p=0.92$, repetition penalty $1.05$, 4,608 tokens/call, 24,576-token rollout context; 8th GPU serving frozen \texttt{RoboBrain2.0-7B} Spotter), collecting 3,360/3,360 valid rollouts across 60 updates on 405 training seeds (disjoint from held-out \texttt{seed=13..96}; 152 overlap SFT; 0 non-trainable rollout drops; 370/420 active groups, 4--7 active per step; 50/420 inactive strictly due to $\sigma_g \le 10^{-6}$; on-policy training strict SR rising from 68.6\% on steps 1--10 to 80.5\% on steps 51--60).
Held-out evaluation uses greedy decoding (repetition penalty $1.05$, 4,608 tokens/call, 65,536 context; plus a 16,384-token / 128,000-context Base diagnostic).

\paragraph{Reproducibility and Deterministic Offline Replay.}
Every LIBERO-PRO and Standard LIBERO episode archives exact model IDs (\texttt{deepseek-v41-flash-1017} and \texttt{kimi-k3-1}, high reasoning effort, max output 8,192 tokens, context 262,144; event Spotter \texttt{glm-5-3-flash}, low reasoning effort), frozen checkpoints (\texttt{sam3.pt}, Contact-GraspNet, official \texttt{pi05\_libero}), byte-exact system-prompt SHA-256 hashes, raw API requests/responses/token usage, camera parameters, initial MuJoCo XML/state snapshots, and every executed 7D control vector.
An automated auditor verifies schema, budgets, and prompt SHA-256 across all episodes, and a standalone offline simulator replays saved 7D control vectors without network access to confirm bit-consistent outcomes. All code, prompts, pipelines, and audited traces will be released upon acceptance.

\section{Cross-Benchmark Pure-RGB Zero-Shot Case Study (\texttt{libero\_10} \& RoboSuite 1.4.1)}
\label{app:cross}

Table~\ref{tab:cross} provides the complete 5-task transfer breakdown summarized in Section~\ref{sec:res_hanoi}.

\begin{table}[htbp]
\centering
\caption{\textbf{Cross-benchmark zero-shot case study on five representative \texttt{libero\_10} and RoboSuite 1.4.1 tasks} (\texttt{Gemini-4-Argon}, \texttt{vel\_clip=0.65}, cold-start $\mathcal{V}_0=\emptyset$, local \texttt{RoboBrain2.0-7B} Spotter) vs.\ matched \emph{Default Step-Wise RUA} (8-step, \texttt{gen} only). \texttt{Tool Reuse} reports pooled primitive \texttt{select} rate (distinct from task success); \texttt{Runtime Err} reports Spotter parse/timeout failures.}
\label{tab:cross}
\resizebox{\linewidth}{!}{%
\begin{tabular}{llcccccccc}
\toprule
& & \multicolumn{3}{c}{Default Step-Wise RUA (8-step)} & \multicolumn{5}{c}{FlashRUA (Action Queue + Spotter)} \\
\cmidrule(lr){3-5} \cmidrule(lr){6-10}
Suite & Task (Manipulation Challenge) & Solved & Wakeups & Sim-Sched.\ Wall (s) & Solved & Wakeups & Actions & Sim-Sched.\ Wall (s) & Tool Reuse / Runtime Err \\
\midrule
\texttt{libero\_10} & T0: Alphabet soup + tomato sauce in basket & \checkmark & 46 & 971.0 & \checkmark & \textbf{13} (3.54$\times$) & 25 & \textbf{431.4} (2.25$\times$) & 100.0\% / 0/25 \\
\texttt{libero\_10} & T2: Turn on stove + moka pot on burner & \checkmark & 37 & 709.5 & \checkmark & \textbf{13} (2.85$\times$) & 16 & \textbf{323.1} (2.20$\times$) & 100.0\% / 0/11 \\
RoboSuite 1.4.1 & \texttt{NutAssemblySquare} (6-DoF nut on peg) & \checkmark & 17 & \textbf{344.8} & \checkmark & \textbf{10} (1.70$\times$) & 13 & 359.5 (0.96$\times$) & 100.0\% / 0/9 \\
RoboSuite 1.4.1 & \texttt{Door} (lever unlatch + swing open) & \checkmark & 17 & 361.7 & \checkmark & \textbf{10} (1.70$\times$) & 11 & \textbf{335.6} (1.08$\times$) & 72.7\% / 0/2 \\
RoboSuite 1.4.1 & \texttt{ToolHang} (frame slot + wrench hang) & $\times$ & 63 & 1614.9 & $\times$ & \textbf{19} (3.32$\times$) & 27 & \textbf{427.7} (3.78$\times$) & 100.0\% / 0/6 \\
\midrule
\multicolumn{2}{l}{\textbf{Mean across All 5 Tasks (4/5 Solved Both)}} & 4/5 & 36.0 & 800.4 & 4/5 & \textbf{13.0} (\textbf{2.77$\times$}) & 18.4 & \textbf{375.5} (\textbf{2.13$\times$}) & 96.7\% / 0/53 \\
\multicolumn{2}{l}{Mean on Long-Horizon \texttt{libero\_10} (T0, T2)} & 2/2 & 41.5 & 840.2 & 2/2 & \textbf{13.0} (\textbf{3.19$\times$}) & 20.5 & \textbf{377.3} (\textbf{2.23$\times$}) & 100.0\% / 0/36 \\
\bottomrule
\end{tabular}}
\end{table}

\section{Single-Action Binary Visual Stopping on \texttt{libero\_spatial}}
\label{app:spatial}

Tables~\ref{tab:stop_ablation}--\ref{tab:stop_ablation_full} provide the aggregate summary and complete per-task (\texttt{T0}--\texttt{T9}) results corresponding to Section~\ref{sec:res_hanoi}.

\begin{table}[htbp]
\centering
\caption{\textbf{Summary of single-action binary visual stopping ($m=1$, no Action Queues) across all 10 \texttt{libero\_spatial} tasks (\texttt{gpt-6.2-astra}, 400 steps, \texttt{vel\_clip=0.9}).}}
\label{tab:stop_ablation}
\resizebox{\linewidth}{!}{%
\begin{tabular}{lccccc}
\toprule
Method & Success (Seen / Unseen / All) & Mean Solved (Calls, Wall) & Overall Mean (Calls, Planner, Wall) & Tool Reuse & Runtime Err \\
\midrule
B1: Step-Wise (8-step, \texttt{gen} only) & 20\% / 20\% / 20\% (2/10) & 32.0, 1433.6\,s & 38.6, 463.9\,s, 1343.6\,s & 0.0\% & -- \\
B2: Clock-Only (12-step, $\mathcal{V}^*$) & 40\% / \textbf{60\%} / 50\% (5/10) & \textbf{11.0, 184.6\,s} & \textbf{17.0, 158.3\,s, 337.9\,s} & \textbf{100.0\%} & -- \\
Cloud Spotter (\texttt{gpt-6.2-sol}) & \textbf{60\%} / 40\% / 50\% (5/10) & 17.6, 715.3\,s & 20.4, 223.4\,s, 821.7\,s & 99.5\% & 0/280 \\
Local Spotter (\texttt{RoboBrain2.0-7B}) & \textbf{60\%} / \textbf{60\%} / \textbf{60\% (6/10)} & 15.0, 318.7\,s & 21.2, 227.0\,s, 427.0\,s & \textbf{100.0\%} & \textbf{0/290} \\
\bottomrule
\end{tabular}}
\vspace{3pt}
\par\noindent\begin{minipage}{\linewidth}\footnotesize
\emph{Unmatched reference:} B0 Long-Horizon CaP (60-step open-loop, 300 steps, \texttt{vel\_clip=0.6}, \texttt{T0}--\texttt{T4}) scores 0.0\% (0/5), 5.2 calls, 112.8\,s planner, 155.9\,s wall.
\end{minipage}
\end{table}

\begin{table}[htbp]
\centering
\caption{\textbf{Per-task single-action binary visual stopping ($m=1$, no Action Queues) on all 10 \texttt{libero\_spatial} tasks (\texttt{gpt-6.2-astra}, 400 steps, \texttt{vel\_clip=0.9}).} Cells report outcome (\checkmark/$\times$), planner calls (C), and wall time (s); bottom rows give split success and pooled tool-reuse / runtime-error rates.}
\label{tab:stop_ablation_full}
\resizebox{\linewidth}{!}{%
\begin{tabular}{llcccc}
\toprule
Task & Bowl Location / Summary & B1: Step-Wise & B2: Clock-Only & Cloud Spotter (\texttt{gpt-6.2-sol}) & Local Spotter (\texttt{RoboBrain2.0-7B}) \\
\midrule
T0 & between plate and ramekin & $\times$ (50C, 1071.0\,s) & \checkmark\ (10C, 117.0\,s) & $\times$ (18C, 630.0\,s) & \checkmark\ (15C, 424.0\,s) \\
T1 & next to ramekin & $\times$ (20C, 902.8\,s) & $\times$ (16C, 550.0\,s) & \checkmark\ (16C, 575.9\,s) & $\times$ (34C, 449.6\,s) \\
T2 & from table center & \checkmark\ (29C, 1626.7\,s) & $\times$ (15C, 205.1\,s) & $\times$ (10C, 353.1\,s) & \checkmark\ (13C, 201.3\,s) \\
T3 & on cookie box & $\times$ (50C, 2041.3\,s) & \checkmark\ (12C, 242.1\,s) & \checkmark\ (21C, 1015.1\,s) & \checkmark\ (24C, 509.7\,s) \\
T4 & in top drawer of cabinet & $\times$ (50C, 2283.6\,s) & $\times$ (35C, 971.6\,s) & \checkmark\ (30C, 1338.4\,s) & $\times$ (39C, 1028.0\,s) \\
\midrule
T5 & on ramekin & $\times$ (50C, 1515.3\,s) & $\times$ (15C, 326.6\,s) & \checkmark\ (10C, 326.3\,s) & $\times$ (12C, 129.0\,s) \\
T6 & next to cookie box & $\times$ (35C, 669.8\,s) & \checkmark\ (11C, 147.8\,s) & \checkmark\ (11C, 320.7\,s) & \checkmark\ (10C, 138.1\,s) \\
T7 & on stove & \checkmark\ (35C, 1240.5\,s) & \checkmark\ (10C, 197.8\,s) & $\times$ (35C, 1328.0\,s) & \checkmark\ (14C, 162.7\,s) \\
T8 & next to plate & $\times$ (17C, 723.6\,s) & \checkmark\ (12C, 218.1\,s) & $\times$ (15C, 1073.5\,s) & \checkmark\ (14C, 476.7\,s) \\
T9 & on wooden cabinet & $\times$ (50C, 1361.0\,s) & $\times$ (34C, 402.4\,s) & $\times$ (38C, 1256.6\,s) & $\times$ (37C, 750.7\,s) \\
\midrule
\multicolumn{2}{l}{\textbf{Success (Seen / Unseen / ALL)}} & 20\% / 20\% / \textbf{20\% (2/10)} & 40\% / \textbf{60\%} / 50\% (5/10) & \textbf{60\%} / 40\% / 50\% (5/10) & \textbf{60\%} / \textbf{60\%} / \textbf{60\% (6/10)} \\
\multicolumn{2}{l}{Mean Solved (Calls, Wall)} & 32.0C, 1433.6\,s & \textbf{11.0C, 184.6\,s} & 17.6C, 715.3\,s & 15.0C, 318.7\,s \\
\multicolumn{2}{l}{Mean Failed (Calls, Wall)} & 40.2C, 1321.1\,s & \textbf{23.0C, 491.1\,s} & 23.2C, 928.2\,s & 30.5C, 589.3\,s \\
\multicolumn{2}{l}{Overall Mean (Calls, Planner, Wall)} & 38.6C, 463.9\,s, 1343.6\,s & \textbf{17.0C, 158.3\,s, 337.9\,s} & 20.4C, 223.4\,s, 821.7\,s & 21.2C, 227.0\,s, 427.0\,s \\
\multicolumn{2}{l}{Pooled Tool Reuse / Runtime Err} & 0.0\% / -- & \textbf{100.0\%} / -- & 99.5\% / 0/280 & \textbf{100.0\%} / \textbf{0/290} \\
\bottomrule
\end{tabular}}
\end{table}

\end{document}